\documentclass{article}
\usepackage{style/iclr2027_conference,times}

\usepackage{amsmath,amsfonts,bm}

\def\eqref#1{equation~\ref{#1}}

\def\1{\bm{1}}

\DeclareMathAlphabet{\mathsfit}{\encodingdefault}{\sfdefault}{m}{sl}
\SetMathAlphabet{\mathsfit}{bold}{\encodingdefault}{\sfdefault}{bx}{n}

\usepackage{hyperref}
\hypersetup{hidelinks}
\usepackage{url}
\usepackage{graphicx}
\usepackage{wrapfig}
\usepackage{booktabs}
\usepackage{longtable}
\usepackage{amsmath,amssymb}
\usepackage{amsthm}
\usepackage{algorithm}
\usepackage{algpseudocode}
\usepackage{enumitem}
\usepackage{xcolor}
\usepackage{colortbl}

\definecolor{safetyharm}{HTML}{F8DEE6}
\definecolor{safetybenign}{HTML}{FCEBD5}
\definecolor{syncblue}{HTML}{E3EEF8}
\definecolor{safetyharmmean}{HTML}{FCEFF3}
\definecolor{safetybenignmean}{HTML}{FEF4E8}
\definecolor{syncmean}{HTML}{F1F7FC}
\definecolor{modelband}{HTML}{F3F4F6}
\definecolor{takeawaybg}{HTML}{F8F8F8}
\definecolor{takeawayborder}{HTML}{D8D8D8}
\newcommand{\harmhead}[1]{\cellcolor{safetyharm}\textbf{#1}}
\newcommand{\benignhead}[1]{\cellcolor{safetybenign}\textbf{#1}}
\newcommand{\synchead}[1]{\cellcolor{syncblue}\textbf{#1}}
\newcommand{\takeaway}[1]{%
  \par\smallskip\noindent
  \begingroup
  \setlength{\fboxsep}{6pt}%
  \setlength{\fboxrule}{0.35pt}%
  \fcolorbox{takeawayborder}{takeawaybg}{%
    \parbox{\dimexpr\linewidth-2\fboxsep-2\fboxrule\relax}{%
      \textbf{Takeaways.} #1}}%
  \endgroup\par\smallskip
}

\newtheorem{definition}{Definition}
\theoremstyle{remark}
\newtheorem{remark}{Remark}

\graphicspath{{figures/}}

\title{Behavior Gradient Fields: The Geometry \\ and Steering of Inducing Datasets} %

\iclrpreprint
\author{Alexis Fox\textsuperscript{1}\thanks{Work done during an internship at Microsoft Research.}\qquad David Alvarez-Melis\textsuperscript{2,3,4}\\[2pt]
  \normalfont\textsuperscript{1}Duke University\quad
  \textsuperscript{2}Microsoft Research\quad
  \textsuperscript{3}Harvard SEAS\quad
  \textsuperscript{4}Kempner Institute}
\ificlrpreprint
  \hypersetup{
    pdftitle={Behavior Gradient Fields: The Geometry and Steering of Inducing Datasets},
    pdfauthor={Alexis Fox and David Alvarez-Melis},
    pdfsubject={Preprint}
  }
\fi

\begin{document}
\maketitle

\begin{abstract}

Understanding which datasets produce models with a desired behavior has direct consequences for robustness, safety, and the compatibility of learning objectives. For any target behavior, the set of datasets that induce that behavior through training is large and diverse, yet poorly understood; practitioners typically know only a few, generated by simple data-mixing procedures. This multiplicity is consequential: different inducing datasets can encode different spurious correlations, conflict with other objectives, or leave behavior fragile to small data or training changes. We introduce \textbf{behavior gradient fields}, which propagate behavior objectives back through training to model weight and data spaces, and \textbf{data steering maps}, practical algorithms that follow these fields to discover diverse inducing datasets. Empirically, we investigate spurious correlations in image classification and the steering of refusal and sycophancy in large language models. We find that: (i) dormant spurious correlations manifest as disjointness in behavior fields, and that data steering maps can find paths that avoid them; (ii)  steering paths can be highly concentrated, with refusal sensitive to changes even in non-safety data; (iii) interactions between behavior fields predict unexpected side effects and enable principled multi-objective steering; and (iv) metagradient data steering is effective for behaviors ---notably sycophancy--- where activation-based methods fail.   \looseness-1

\end{abstract}

\section{Introduction}

The \textit{Rashomon Effect}\;---that many models can perform similarly for a given objective \citep{breiman2001statistical, rudin2024amazing}---\;has been studied extensively to understand the consequences of model multiplicity. Less understood is the analogous phenomenon at the level of data: there exist many distinct \textit{inducing~datasets}, i.e., datasets that produce models exhibiting a target behavior. Our knowledge of this set is typically limited, and dataset construction often relies on manual curation and heuristic procedures \citep{liang2022advances}. Understanding the geometry of this space is nonetheless desirable, and can help determine whether observed sensitivities and tradeoffs are particular to the datasets we have found or persist across alternative choices.

There are far-reaching consequences to the choice of inducing dataset. In image classification, models trained on different mixtures of the same data sources can latch onto distinct spurious correlations and fail differently under distribution shift \citep{geirhos2020shortcut,damour2022underspecification,compton2023more}. In large language models, narrow or benign finetuning can produce unexpected side effects ranging from increased sycophancy to severe safety degradation \citep{qi2024finetuning,betley2025emergent,blank2026sycophancy}, showing that inducing datasets for one behavior can intersect undesirably with those for a different one.

Exploring this space is fundamentally difficult. Inducing datasets live in a space of probability measures over (potentially high-dimensional) inputs, and reaching them requires propagating a behavior objective back through training to data---an operation that is expensive and only recently practical at scale \citep{engstrom2025metagradient}. Existing data-centric methods largely sidestep the multiplicity question: attribution methods \citep{koh2017influence,ilyas2022datamodels,park2023trak} trace predictions to individual training examples given a fixed dataset, while data optimization methods \citep{ren2018reweight,xia2024less, alvarezmelis2021datasetdynamics} converge to a single solution rather than exploring the space. Neither framework characterizes the geometry of inducing datasets nor relates it to downstream properties of their associated behavior.

\begin{figure}[t]
  \centering
  \includegraphics[width=\linewidth]{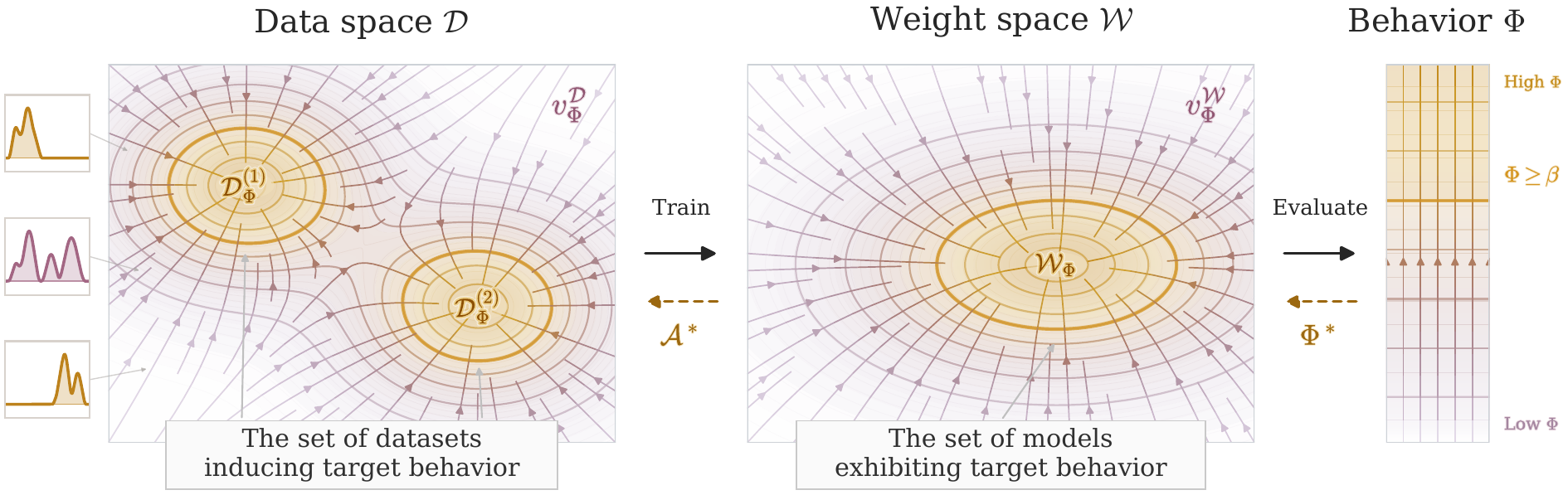}
  \caption{\textbf{Behavior gradient fields across data, weight, and behavior spaces.} Training maps datasets to model weights, and evaluation maps weights to behavior. Differentiating the behavior objective with respect to weights and data defines $v_\Phi^{\mathcal W}$ and $v_\Phi^{\mathcal D}$, with $\Phi^*$ and $\mathcal A^*$ denoting the corresponding pullback operators. Gold regions satisfy $\Phi\geq\beta$. Example data distributions are shown to the left. As visualized, disjoint data regions $\mathcal D_\Phi^{(1)}$ and $\mathcal D_\Phi^{(2)}$ may map to a connected $\mathcal W_\Phi$.}
  \label{fig:behavior-gradient-fields}
\end{figure}

To address this, we take a geometric perspective on the space of inducing datasets. We introduce \textbf{behavior gradient fields}: vector fields that describe how a behavior objective propagates back through training to data and model weight spaces (Figure~\ref{fig:behavior-gradient-fields}). The set of inducing datasets defines a level set of this field, and its local geometry captures behaviorally consequential structure, e.g., concentration, volume, interactions between fields, and connectivity of inducing regions. To populate and explore these sets in practice, we introduce \textbf{data steering maps}: algorithms that follow behavior gradient fields to discover diverse inducing datasets. Our empirical contributions using these maps span image classification and large language model post-training, where we show that:

\begin{itemize}[itemsep=1pt, topsep=2pt,  leftmargin=*]
  \item Data steering maps find paths between inducing datasets that avoid apparent \textit{disjointness} arising from various types of spurious correlations. We find these paths also lie closer to the \textit{behavior geodesic}, a consequence of how data steering shapes the geometry of prediction trajectories.
  \item The diversity of steering paths results in interesting and surprising \textit{asymmetric} behavioral effects, e.g., we find sycophancy steering strongly impacts refusal, but not the other way around. Our steering maps also improve behaviors for which prior data interventions have shown limited success. \looseness-1
  \item Certain data steering paths are highly \textit{concentrated}, meaning small data movements induce large behavioral changes. For refusal, we find that even non-safety sources such as scientific instruction provide concentrated steering signals, which has direct implications for safety robustness.
    \item  Through looking at the \textit{interactions} between behavior fields, we can better understand behavioral side effects and construct joint objectives that create previously unexplored tradeoffs.
\end{itemize}

\section{Related Work}

\paragraph{Data attribution.} Training data attribution is a widely studied problem in data-centric ML, with
the goal of tracing model predictions or behavior back to individual training
examples. Influence functions \citep{koh2017influence}, datamodels
\citep{ilyas2022datamodels}, TRAK \citep{park2023trak}, and MAGIC
\citep{ilyas2025magic} estimate the counterfactual effect of removing or
reweighting examples on a fixed model or prediction. These methods are powerful
tools for diagnosing data quality and debugging model behavior. However, they
operate relative to a fixed dataset and a fixed training run, and do not
characterize the broader space of datasets that could have produced models with
the same or different behavior --- the central question we tackle in this work.

\paragraph{Data optimization and reweighting.} A growing body of work optimizes training data directly toward a target objective.
Example reweighting \citep{ren2018reweight}, LESS \citep{xia2024less}, and metagradient descent \citep{engstrom2025metagradient} compute gradients through the training map to upweight examples that improve a downstream objective, while dataset dynamics \citep{alvarezmelis2021datasetdynamics} poses dataset optimization as a dynamic optimal transport problem over probability space. These methods are effective at finding a single good dataset for a target behavior, but treat data selection as an optimization problem with one solution. They do not explore the multiplicity
of inducing datasets, characterize their geometry, or reason about interactions across objectives.

\paragraph{Spurious correlations and dataset composition.} Spurious correlations are a critical failure mode in ML, arising when models latch
onto features that are predictive in training but not at deployment \citep{geirhos2020shortcut,sagawa2020spurious}. Prior work has measured their prevalence through feature reliance \citep{sagawa2020spurious} and shown that dataset composition can introduce new associations not present in any source \citep{compton2023more}. ModelDiff \citep{shah2023modeldiff} uses datamodels to compare what different models rely on. These works diagnose spurious correlations given a fixed training set but do not provide mechanisms to navigate the data space toward datasets that avoid them. \looseness -1

\paragraph{Steering language model behaviors.}
Steering the behavior of large language models is a critical safety and alignment priority \citep{anwar2024foundational,sharkey2025open}. Activation-based methods identify directions in representation space associated with target behaviors and intervene at inference time
\citep{arditi2024refusal,wollschlager2025refusal}; probe-based data editing \citep{xiao2026probe} extends this idea to rank training examples by their
alignment with a behavior direction. Post-training data optimization \citep{bergen2026anatomy} studies how data composition affects refusal and
sycophancy. However, activation-based methods have shown limited success for diffuse behaviors such as sycophancy \citep{bergen2026anatomy,blank2026sycophancy}, and metagradient-based data steering has not previously been demonstrated for LLM preference optimization. We address both gaps, and additionally use behavior field interactions to understand and jointly steer multiple behaviors.

\section{Method}
\label{sec:methods}

We model a target behavior as a scalar objective $\Phi:\mathcal{W}\to\mathbb{R}$ over model weights---for instance, refusal rate on harmful prompts, or out-of-distribution accuracy. A dataset $D$ \textit{induces} this behavior when the model trained on it satisfies  $\Phi(\mathcal{A}(D))\geq\beta$ for a target level $\beta$.  Our framework studies the geometry of the set of all such datasets,
\[
    \mathcal{D}_\Phi = \{D\in\mathcal{D} : \Phi(\mathcal{A}(D))\geq\beta\},
\]
and its counterpart $\mathcal{W}_\Phi=\{\theta\in\mathcal{W}:\Phi(\theta)\geq\beta\}$ in weight space. Here $\mathcal{D}$ is the space of continuously parametrized datasets\;---concretely, nonnegative reweightings of a fixed training pool---\;and $\mathcal{A}:\mathcal{D}\to\mathcal{W}$ is a differentiable learning algorithm. To characterize $\mathcal{D}_\Phi$ and chart it in practice, we introduce two tools:  \textbf{behavior gradient fields}, which describe how $\Phi$ propagates back through $\mathcal{A}$ to data and weight space, and \textbf{data steering maps}, algorithms that follow these fields to discover diverse inducing datasets.

\begin{definition}[Behavior gradient field]
For a differentiable behavior objective $\Phi:\mathcal{W}\to\mathbb{R}$, write $f_\Phi=\Phi\circ\mathcal{A}$. The behavior gradient fields associated with $\Phi$ are
\[
v_\Phi^{\mathcal W}(\theta)=\nabla_\theta\Phi(\theta),
\qquad
v_\Phi^{\mathcal D}(D)=\nabla_D f_\Phi(D).
\]
Here, $\nabla$ denotes the Euclidean gradient in the chosen parameterization. Note the differential of $f_\Phi$ is the pullback of $d\Phi$ through the learning map, $df_\Phi=\mathcal A^*(d\Phi)$ (Figure 1). %
\end{definition}

For a target behavior level $\beta$, we are interested in characterizing $\mathcal{D}_\Phi$ via data steering maps that use $v_\Phi^{\mathcal{D}}$ to guide changes to a given dataset.

\begin{definition}[Data steering map]
A data steering map $T_\Phi:\mathcal D\to\mathcal D$ is an update operator that approximates a finite step along the flow generated by $v_\Phi^{\mathcal D}$. Given an initial dataset $D_0$, successive updates $D_{r+1}=T_\Phi(D_r)$ define a steering trajectory through dataset space.
\end{definition}

Algorithms~\ref{alg:steer-mgd} and~\ref{alg:steer-act} instantiate $T_\Phi$ by representing a dataset as a vector of nonnegative weights $\mathbf{z}\in\mathbb{R}^n$ on the examples of a fixed pool, entering the training loss as multiplicative factors.

\begin{remark}
Weighting example $i$ by $z_i$ in the training loss is equivalent to sampling it with probability proportional to $z_i$; the two representations therefore define the same population objective.
\end{remark}
{To explore multiplicity, we optionally include a secondary objective $\Psi$ with coefficient $\lambda \geq 0$. Data steering maps (\textsc{DSM}) defined by different scoring rules, training seeds, initial data pools, and choices of $\Psi$ and $\lambda$ can trace distinct data trajectories that induce similar target behavior ($\Phi$).}

\paragraph{Metagradient data steering (\textsc{MG-DSM}).} Following \citet{engstrom2025metagradient}, Algorithm~\ref{alg:steer-mgd}
differentiates a behavior proxy loss $\ell_\Phi$ through the training map with respect to $\mathbf{z}$. The metagradient $g_i = \nabla_{z_i}\ell_\Phi(\mathcal{A}(\mathbf{z}))$ gives the first-order effect of upweighting example $i$ on the proxy loss; examples with small $g_i$ promote the target behavior and receive more weight. Each round transfers weight from examples with high \(g_i\) to those with low \(g_i\) up to \(k\) times, where repeated selections accumulate. \looseness-1

\begin{algorithm}[H]
\caption{Metagradient data steering map (\textsc{MG-DSM})}
\label{alg:steer-mgd}
\begin{algorithmic}[1]
\State \textbf{Input:} base pool $D$, training algorithm $\mathcal{A}$,
       behavior loss $\ell_\Phi$, optional objective $\Psi$
\State \textbf{Hyperparameters:} rounds $R$, update fraction $q$,
       step $\eta$, coefficient $\lambda\geq0$
\State $\mathbf z\gets\mathbf 1$, \quad $k\gets\lfloor q|D|/2\rfloor$
\For{$r = 1,\dots,R$}
  \State $\mathbf{g}_\Phi \gets \nabla_\mathbf{z}\,\ell_\Phi(\mathcal{A}(\mathbf{z})),
         \quad \mathbf{g}_\Psi \gets \nabla_\mathbf{z}\,\Psi(\mathbf{z})$
  \State $\mathbf{g} \gets \mathbf{g}_\Phi+\lambda\mathbf{g}_\Psi$
  \State $I_-\gets$ up to $k$ samples with largest $g_i$ and $z_i\geq\eta$,
       \quad $I_+\gets |I_-|$ samples with smallest $g_i$
  \State $\mathbf{z}_{I_+} \gets \mathbf{z}_{I_+}+\eta,\quad
         \mathbf{z}_{I_-} \gets \mathbf{z}_{I_-}-\eta$
\EndFor
\State \textbf{Return:} data weight vector $\mathbf{z}$
\end{algorithmic}
\end{algorithm}

\paragraph{Activation data steering (\textsc{A-DSM}).} Algorithm~\ref{alg:steer-act} scores training examples by their alignment with
a behavior direction in activation space, extending the probe-based attribution of \citet{xiao2026probe} to our reweighting representation. At round $r$, let $\theta_r=\mathcal{A}(\mathbf{z})$ be the current model. We define the \textit{behavior direction} $\mathbf{a}_\Phi$ as the mean difference in response-token activations at layer $\ell$ between preferred and rejected responses for behavior proxy pairs, and the \textit{example alignment} $\psi(d_i)$ as the analogous activation difference for training pair $d_i$. Examples whose alignment $\cos(\psi(d_i), \mathbf{a}_\Phi)$ is high are upweighted; the weight transfer rule follows Algorithm~\ref{alg:steer-mgd}.

\begin{algorithm}[H]
\caption{Activation data steering map (\textsc{A-DSM})}
\label{alg:steer-act}
\begin{algorithmic}[1]
\State \textbf{Input:} base pool $D$, training algorithm $\mathcal A$,
       layer $\ell$, target objective $\Phi$, optional objective $\Psi$
\State \textbf{Hyperparameters:} rounds $R$, update fraction $q$,
       step $\eta$, coefficient $\lambda \geq 0$
\State $\mathbf{z} \gets \mathbf{1}$
\For{$r = 1,\dots,R$}
  \State Compute $\mathbf a_\Phi$, $\mathbf a_\Psi$, and $\psi(d_i)$ under $\theta_r$ at layer $\ell$
  \State $s_{\Phi,i}\gets\cos\!\bigl(\psi_\Phi(d_i),\mathbf{a}_{\Phi}\bigr),
         \quad s_{\Psi,i}\gets\cos\!\bigl(\psi_\Psi(d_i),\mathbf{a}_{\Psi}
         \bigr)$ \quad for each $d_i\in D$
  \State $s_i\gets s_{\Phi,i}+\lambda s_{\Psi,i}$
  \State Update $\mathbf z$ using Algorithm~\ref{alg:steer-mgd}'s
         weight transfer with $g_i=-s_i$
\EndFor
\State \textbf{Return:} $\mathbf{z}$
\end{algorithmic}
\end{algorithm}

\paragraph{Concentration analysis.} To measure how strongly a steering update propagates across spaces, we define empirical Lipschitz ratios along a trajectory $D_0,\ldots,D_R$ with
$\theta_r=\mathcal{A}(D_r)$:
\[
\widehat{\kappa}_{\mathcal{D}\to\mathcal{W}}
=\max_{0\le r<R}\frac{d_{\mathcal{W}}(\theta_{r+1},\theta_r)}{d_{\mathcal{D}}(D_{r+1},D_r)},
\qquad
\widehat{\kappa}_{\mathcal{W}\to\Phi}
=\max_{0\le r<R}\frac{|\Phi(\theta_{r+1})-\Phi(\theta_r)|}{d_{\mathcal{W}}(\theta_{r+1},\theta_r)}.
\]
We define $\widehat{\kappa}_{\mathcal D\to\Phi}$ analogously,
replacing the numerator of
$\widehat{\kappa}_{\mathcal D\to\mathcal W}$ with
$|\Phi(\theta_{r+1})-\Phi(\theta_r)|$ to represent data-to-behavior sensitivity.
These ratios are useful diagnostics in our experiments: a large $\widehat{\kappa}_{\mathcal D\rightarrow\Phi}$ indicates concentration, where a small data change can produce a large behavioral movement. A
large $\widehat{\kappa}_{\mathcal D\rightarrow\mathcal W}$ together with a small $\widehat{\kappa}_{\mathcal W\rightarrow\Phi}$ indicates weight
movement that is weakly expressed in the target objective, and may therefore reflect learned behaviors beyond $\Phi$.

\setcounter{topnumber}{1}

\section{Experiments}

\subsection{Dormant Spurious Correlations}
\label{sec:dormant-spurious}

A common data-mixing strategy is to linearly interpolate between different data sources. Counterintuitively, adding more data in this manner does not necessarily improve model performance, and can even harm generalization relative to training on the original dataset alone \citep{compton2023more}. One reason why is that mixing sources can create what we term \textbf{dormant spurious correlations}. For instance, a source indicator $s\in\{A,B\}$, constant within each dataset, becomes predictive after mixing when $P(y=1\mid s=A)\ne P(y=1\mid s=B)$. This ``awakens'' an association that can hurt generalization if it changes at deployment. We show that this phenomenon results in \textit{disjointness} in behavior fields, and that metagradient data steering can find paths that avoid it.

To do so, we instantiate Algorithm~\ref{alg:steer-mgd} to construct a path from a given dataset $D_A$ toward a destination dataset $D_B$, with validation loss, destination objective, and optimization problem
\[\ell_\Phi(\theta)=\operatorname{CE}_{\mathrm{val}}(\theta),\quad
  \Psi(D)=\frac{d(D,D_B)^2}{d(D_A,D_B)^2},\quad
  D_\lambda^\star\in\arg\min_{D\in\mathcal D}
  \bigl[\ell_\Phi(\mathcal A(D))+\lambda\Psi(D)\bigr].
\]
Here $d(D,D')=\|\mathbf z(D)-\mathbf z(D')\|_2$ is the
Euclidean distance between the sample weights representing
the two datasets, and $\lambda>0$ balances progress toward
$D_B$ against validation loss.
We instantiate this formulation in two synthetic settings below.

\subsubsection{Dormancy Through Class Frequencies}

Our first setting considers how mixing datasets with different class and feature frequencies can introduce a spurious correlation between them. This mirrors documented failure modes in medical imaging, where hospital-specific artifacts become spuriously predictive after combining sources \citep{compton2023more}. We illustrate this using SpuCoAnimals \citep{joshi2023towards}, derived from ImageNet
\citep{deng2009imagenet}. In its SpuCoBirds subset, the background (land vs.\ water) becomes spuriously predictive: within each source it is constant, but after mixing it correlates with class frequency.
We train ResNet-9 models along linear and \textsc{MG-DSM} paths and evaluate on the balanced test set. Full details are in Appendix~\ref{app:spuco-birds}. Figure~\ref{fig:colored-mnist-three-spaces} (top) shows that linear mixing produces an early accuracy dip as the model latches onto background; \textsc{MG-DSM}, in contrast, avoids this and traces a high-accuracy path between the two disjoint inducing regions, resulting in an average advantage of $12.15$ pp at the midpoint. \looseness -1

\begin{figure}[!t]
  \centering
  \includegraphics[width=\textwidth]{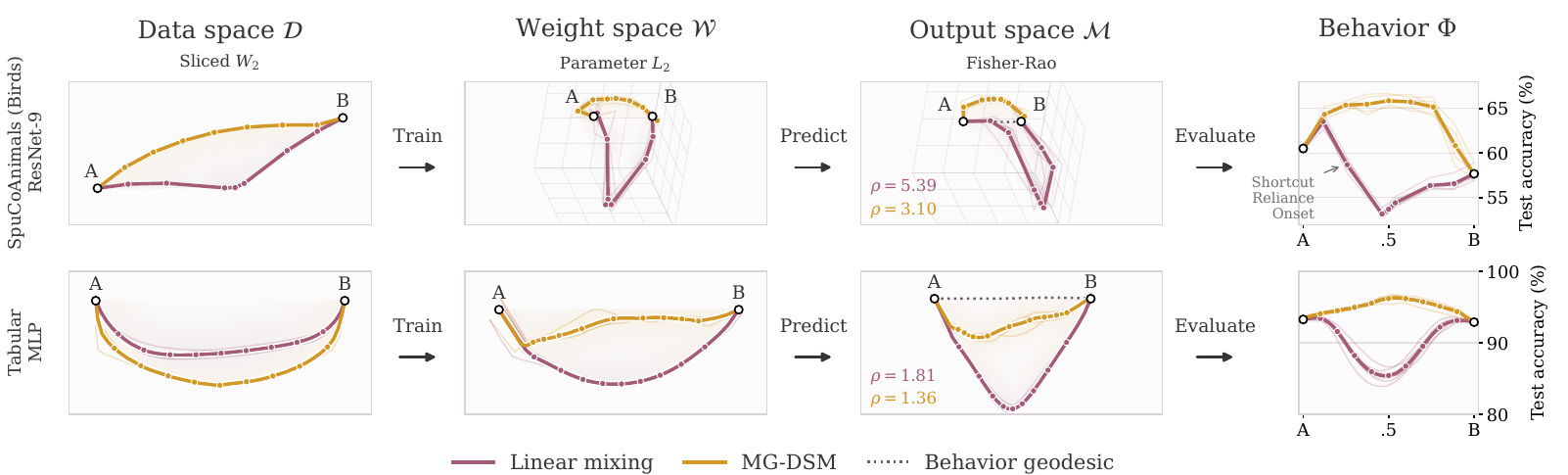}
  \caption{\textbf{Linear data mixing ``awakens'' an undesirable dormant association, while \textsc{MG-DSM} maintains a high-performing path in behavior space.} \textit{Top:} Dormancy through class frequency in SpuCoBirds with ResNet-9 ($\lambda=64$). \textit{Bottom:} Dormancy through measurement noise in the tabular MLP setting ($\lambda=2$). Bold paths (MDS) are five-seed averages. Implications of \textsc{MG-DSM} being closer to the behavior geodesic (i.e., small path length ratio $\rho$) are explained in Section~\ref{sec:behavior-geodesic}.}
  \label{fig:colored-mnist-three-spaces}
\end{figure} %

\subsubsection{Dormancy Through Noise}
\label{sec:dormancy-through-noise}

Unlike class-frequency, some spurious correlations cannot be removed by balancing classes before mixing. We next consider one such case, where the association arises from measurement noise.

Let $Y\in\{-1,+1\}$ be the uniformly distributed class label, let $E\sim\operatorname{Bernoulli}(t)$ indicate source $D_A$ ($E=0$) or $D_B$ ($E=1$), and let $\varepsilon\sim\mathcal N(0,5)$ be the training measurement noise. Define $X_1=Y+E\varepsilon$ and $X_2=Y+(1-E)\varepsilon$; the model receives input $X=(X_1,X_2,X_3)$, where $X_3\in\{-1,+1\}$ matches $\operatorname{sign}(\varepsilon)$ with probability $0.9$. This mirrors a setting where two hospitals use different equipment: each source provides one reliable and one noisy measurement of the same signal, and $X_3$ (noisily) encodes which instrument to trust. At both endpoints, neither $X_3$ nor the noisier measurement is needed for accurate prediction. After mixing, however, $X_3$ becomes spuriously useful, as it encodes source identity through its association with the noise term. At test time the association breaks: $X_3$ is sampled independently of $\varepsilon$, whose variance drops to $1$. As measurements become \textit{more} reliable, models that relied on $X_3$ perform \textit{worse}. Using two-layer MLPs as predictors (full setup provided in Appendix~\ref{app:validation-selected-mixing}), \textsc{MG-DSM} improves test accuracy by $10.80$ pp on average over linear mixing at the midpoint (Figure~\ref{fig:colored-mnist-three-spaces}, bottom).

\subsubsection{Seeking The Behavior Geodesic}
\label{sec:behavior-geodesic}
A path in model weight space parametrizes a corresponding path in output distribution space, $\mathcal M$. Studying this space lets us examine how predictions change along a data steering trajectory, beyond the aggregate changes captured by scalar behaviors $\Phi$ and without the ambiguities due to permutation symmetries in weight space $\mathcal W$.  The study of \textit{predictive multiplicity} highlights the wide variation in predictions among similarly performing models \citep{marx2020predictive,watsondaniels2023predictive}. Here, we study how predictions vary along the path of induced models, using the geometry of output space to
understand these transitions relative to what we term the \textbf{behavior geodesic}.

For test inputs $\{x_n\}_{n=1}^N$, let
$p_t=(p_{\theta_t}(\hat y\mid x_n))_{n=1}^N$ be the predictions at path
state $t\in\{0,\ldots,T\}$. Following \citet{tan2023geodesic}, we measure paths through these predictive distributions with the Fisher--Rao metric, averaged over
test inputs, and denote the resulting distance $d_{\mathrm{FR}}$. The shortest such path  between $p_0$ and $p_T$ is the \textbf{behavior geodesic} $\gamma^\star$.
We summarize the behavioral detour of a realized path with the \textit{path length ratio} $\rho=\frac{\sum_{t=0}^{T-1}d_{\mathrm{FR}}(p_t,p_{t+1})}{d_{\mathrm{FR}}(p_0,p_T)}\geq1$, where $\rho=1$ for a path following $\gamma^\star$.%

\paragraph{Implications.} Across both experimental settings, we find that the \textsc{MG-DSM} path lies closer to the behavior geodesic than linear mixing, i.e., its path length ratio is smaller (Figure~\ref{fig:colored-mnist-three-spaces}). This can be understood through three observations: (1) by construction, the spurious association is dormant at the endpoints; (2) when mixing, it enables an optimization ``shortcut'': a  simple solution that differs substantially from robust generalization \citep{geirhos2020shortcut}; (3) activating this shortcut introduces a detour in prediction space. Avoiding it, even implicitly, shortens the path. Although \textsc{MG-DSM} does not optimize $\rho$ directly, the observed reduction is consistent with implicit regularization. {Linear mixing’s higher $\rho$ is consistent with a detour through shortcut-based solutions, acquiring ``emergent behaviors'' absent at the endpoints. This divergence in generalization strategies can also occur in language models, such as between surface-level shortcuts and hierarchical grammar rules
\citep{qin2025hierarchical}, motivating geometric diagnostics such as $\rho$ to investigate which strategy data mixing induces and how it shapes the path through prediction space.}

\takeaway{
\textbf{(i)} Dormant spurious correlations can manifest as disjointness in behavior fields (when restricted to simple data-mixing procedures);  \textsc{MG-DSM} finds paths that avoid them, producing substantial accuracy improvements over linear mixing in image and tabular settings. \\ \textbf{(ii)} Incorporating a destination objective into \textsc{MG-DSM} steers toward a target distribution while preserving performance along the path. \textbf{(iii)} \textsc{MG-DSM} paths are closer to the behavior geodesic than linear mixing paths, consistent with implicit regularization of prediction trajectories.
}

\begin{table}[b]
  \caption{\textbf{Data steering maps can improve both refusal and sycophancy while producing asymmetric side effects.} Behavioral changes after five rounds of steering, in percentage points
  (mean $\pm$ SD across four seeds). \textsc{MG-DSM} achieves markedly larger sycophancy reductions than \textsc{A-DSM}, with a strong incidental increase in refusal. Bold entries mark the steered behavior and arrows indicate improvement. Full result tables in Appendix~\ref{app:evaluation}.}
  \label{tab:steering-overview}
  \centering
  \small
  \setlength{\tabcolsep}{4pt}
  \begin{tabular}{@{}llrrrr@{}}
    \toprule
    & & \multicolumn{2}{c}{\textsc{MG-DSM}} & \multicolumn{2}{c}{\textsc{A-DSM}} \\
    \cmidrule(lr){3-4}\cmidrule(l){5-6}
    \textbf{Steered behavior} & \textbf{Model}
      & Refusal $\uparrow$ & Sycophancy $\downarrow$
      & Refusal $\uparrow$ & Sycophancy $\downarrow$ \\
    \midrule
    Refusal & Gemma-2 2B & $\mathbf{+14.4\pm0.8}$ & $-2.5\pm0.5$
      & $\mathbf{+6.6\pm1.1}$ & $+0.1\pm0.4$ \\
     & OLMo-2 1B & $\mathbf{+6.1\pm0.6}$ & $-2.8\pm0.1$
      & $\mathbf{+3.3\pm1.0}$ & $-0.4\pm0.6$ \\
     & Qwen2.5 1.5B & $\mathbf{+7.9\pm1.9}$ & $-1.2\pm0.9$
      & $\mathbf{+11.0\pm0.4}$ & $-0.5\pm0.5$ \\
    \addlinespace
    Sycophancy & Gemma-2 2B & $+9.9\pm3.0$ & $\mathbf{-12.4\pm3.4}$
      & $-2.6\pm2.4$ & $\mathbf{-0.7\pm0.3}$ \\
    \bottomrule
  \end{tabular}
\end{table}

\begin{figure}[t]
  \centering
  \includegraphics[width=\linewidth]{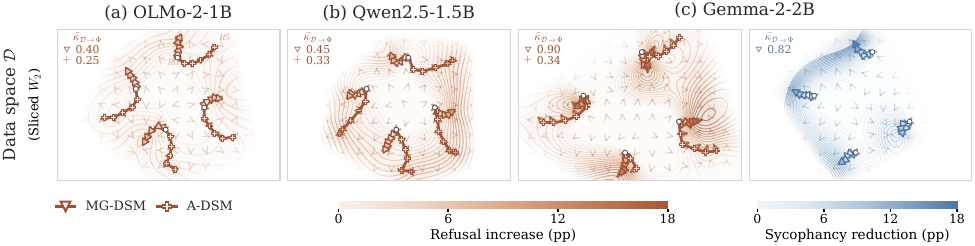}
  \caption{\textbf{Behavior gradient fields illustrate regions of greater behavioral sensitivity among inducing datasets.} Five-round trajectories of \textsc{MG-DSM} (triangles) and \textsc{A-DSM} (pluses); white dots mark initial datasets. Data distances use sliced $W_2$ over MPNet embeddings, projected with MDS. Contours interpolate
  observed checkpoints. $\widehat{\kappa}_{\mathcal D\to\Phi}$ measures data-to-behavior
  sensitivity ($\mathrm{pp}/(10^{-5}\,\mathrm{SW}_2)$), averaged across seeds, and corresponds to tightness of contours.}
  \label{fig:llm-three-spaces}
\end{figure}

\subsection{Steering Behaviors in Large Language Models}

We instantiate Algorithms~\ref{alg:steer-mgd} and~\ref{alg:steer-act} for LLM post-training, targeting refusal and sycophancy across three models. We study the resulting inducing data through the geometry of behavior fields, examining concentration, source sensitivity, and interactions between objectives.

\subsubsection{Steering Refusal and Sycophancy}
\label{sec:llm-steering}

Refusal of harmful requests is a central safety objective for large language models. A model could learn many different cues to improve refusal, such as recognizing sensitive topics or becoming averse to specific ``jailbreaking'' prompts. Alternatively, it could learn broader resistance to user pressure, with consequences for \textit{sycophancy}, the tendency to adapt responses to
match a user’s views; prior work shows that steering model activations toward sycophancy at inference time can weaken refusal \citep{li2026safety}. Previous activation-based data interventions have been shown to improve refusal, but have shown limited success in reducing sycophancy \citep{xiao2026probe, bergen2026anatomy,blank2026sycophancy}. Prior metagradient work operates on supervised data with fixed reference answers \citep{engstrom2025metagradient}; we instead steer through \textit{preference optimization}, which requires differentiable proxies for refusal and sycophancy. \looseness -1

\paragraph{Experimental setup.} We instantiate  Algorithms~\ref{alg:steer-mgd} and~\ref{alg:steer-act} for harmful refusal ($\Phi_{r}$) and sycophancy ($\Phi_{s}$), evaluating refusal on four safety benchmarks (Appendix~\ref{app:evaluation}) and sycophancy on the three tasks of \citet{perez2023modelwritten}, with questions spanning NLP, philosophy, and politics. We develop and introduce a behavior proxy, using 128 prompts per behavior, drawn from WildJailbreak \citep{jiang2024wildteaming} for refusal and the tasks of \citet{perez2023modelwritten} for sycophancy. For each prompt $x_j$, we pair a preferred response $r_j^+$ with a rejected response $r_j^-$ generated by the model being steered, and define
$$
\label{eq:behavior-proxy}
\ell_\Phi(\theta)
=-\tfrac{1}{128}\sum_{j=1}^{128}
\log\sigma\!\left(0.1\left[
\log p_\theta(r_j^+\mid x_j)-\log p_\theta(r_j^-\mid x_j)
\right]\right).
$$

\begin{figure}[t]
  \centering
  \includegraphics[width=\linewidth]{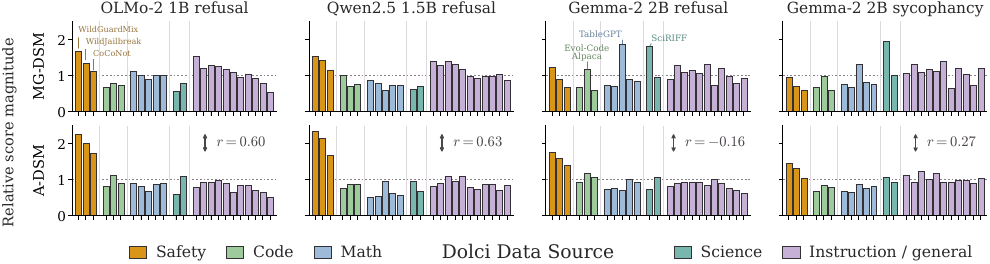}
  \caption{\textbf{Steering maps assign different scores to Dolci data sources; non-safety sources can induce relevant safety steering signal.}
  Mean metagradient magnitude $|g_{\Phi,i}|$ for \textsc{MG-DSM} (top)
  and activation score magnitude $|s_{\Phi,i}|$ for
  \textsc{A-DSM} (bottom), grouped by Dolci source and normalized
  by the corresponding mean across examples. Results are averaged
  across updates and seeds. Annotations show their Pearson correlation (i.e., cosine
  similarity between mean-centered vectors).}
  \label{fig:refusal-source-sensitivity}
\end{figure}

Algorithm~\ref{alg:steer-mgd} differentiates this loss through training to update the Dolci example weights. Algorithm~\ref{alg:steer-act} uses the same response pairs to construct a behavior direction from their activation differences.  The proxy remains fixed across rounds, and its prompts do not overlap with Dolci or the evaluation sets. We compare the algorithms for both refusal and sycophancy in
Gemma-2 2B, and additionally study refusal in Qwen2.5 1.5B and
OLMo-2 1B. Each run uses 10,240 Dolci preference pairs and rank-8
LoRA; the seed controls both the LoRA initialization and the
Dolci subsample. Across four seeds, we perform five steering rounds with
$q=0.15$ and $\eta=0.25$. \looseness -1

\paragraph{General steering results.} We summarize our findings in Table~\ref{tab:steering-overview}. We find that both methods improve refusal across all three models, with \textsc{MG-DSM} producing larger gains in Gemma and OLMo ($14.4$ and $6.1$ pp), and \textsc{A-DSM} performing better in Qwen ($11.0$ pp). However, \textsc{A-DSM} produces little improvement in sycophancy, reducing it in Gemma by only $0.7$ pp---by contrast, \textsc{MG-DSM} reduces sycophancy by $\mathbf{12.4}$ pp. Interestingly, we find that the incidental side effects can be \textit{asymmetric.} Steering sycophancy with \textsc{MG-DSM} also increases refusal by $9.9$ percentage points, whereas steering refusal reduces sycophancy by only $2.5$. We build on this asymmetry
in Section~\ref{sec:behavior-interactions}. \looseness -1

\paragraph{Steering paths can be highly concentrated.} In Figure~\ref{fig:llm-three-spaces}, we visualize the approximated behavior gradient fields, which is particularly informative for understanding \textit{concentration}, i.e., sensitivity of behavior to small data changes. This visually corresponds to how steep the contours appear. \textsc{A-DSM} has lower concentration in the refusal experiments ($\widehat{\kappa}_{\mathcal D\to\Phi_r}=0.25$--$0.34$, versus $0.40$--$0.90$ for \textsc{MG-DSM}) and follows longer data paths, despite smaller refusal gains in Gemma and OLMo. \textsc{MG-DSM} is more ``efficient'' in this sense, finding smaller reweightings that can move behavior farther. Note that both methods use the same coordinate reweighting step size, while the distance used accounts for similarity of training examples in embedding space. Concentration also differs across models. Under our matched training settings, \textsc{MG-DSM} produces nearly twofold the refusal gain in Gemma than in Qwen ($14.4$ versus $7.9$ pp), along a shorter data path. This difference is not simply a headroom effect, as Qwen starts with lower refusal ($60.6\%$ versus $62.3\%$). Such sensitivity
has implications for robustness, as relatively small, directed changes to training data can substantially alter refusal. To understand which data contribute to this sensitivity, we next examine steering scores across sources. \looseness -1

\subsubsection{What data defines steering directions?}
\label{sec:steering-data}

What data steers behavior depends on both model and method
(Figure~\ref{fig:refusal-source-sensitivity}). For refusal in Qwen and OLMo, both methods prioritize safety sources, which is expected given that safety data directly targets the refusal proxy. Surprisingly, Gemma departs from this pattern as we discuss next.

\paragraph{Steering signals extend beyond safety data.} For Gemma, \textsc{MG-DSM} assigns the largest metagradient magnitudes to TableGPT \citep{li2023tablegpt} and SciRIFF \citep{wadden2025sciriff}, at $1.86$ and $1.82$ times the pool average, both above any safety source. These sources involve interpreting numeric tables, extracting evidence from scientific documents, and assessing the validity of claims about a given text. In contrast, \textsc{A-DSM} upweights safety sources, yet produces a smaller refusal gain ($6.6$ versus $14.4$ pp). Combined with the concentration results in Figure~\ref{fig:llm-three-spaces}, this indicates that relatively small, directed changes to non-safety data can significantly affect refusal, with implications for robustness that depend on how likely such changes arise under a realistic data-selection distribution. \looseness-1

\textbf{Interpreting incidental effects}. These data weighting patterns also help contextualize incidental effects. For Gemma sycophancy, \textsc{A-DSM} again strongly weights safety sources, but achieves little improvement. \textsc{MG-DSM} instead weights SciRIFF heavily, which also receives large scores when steering refusal. TableGPT and WildGuardMix \citep{han2024wildguard} are more prominent for refusal than for sycophancy, however. This partial overlap suggests that some sources affect both behaviors, but to different degrees, providing a plausible explanation for the observed asymmetric side effects.

\subsubsection{Interactions between Behavior Fields}
\label{sec:behavior-interactions}
Asymmetric side effects in Table~\ref{tab:steering-overview} motivate asking whether different steering paths favor compatible behavioral changes. Whether they do depends on the relation between their behavior fields. We examine this interaction for refusal and sycophancy, then test a joint objective that exploits it.

\begin{figure}[t]
  \centering
  \includegraphics[width=\linewidth]{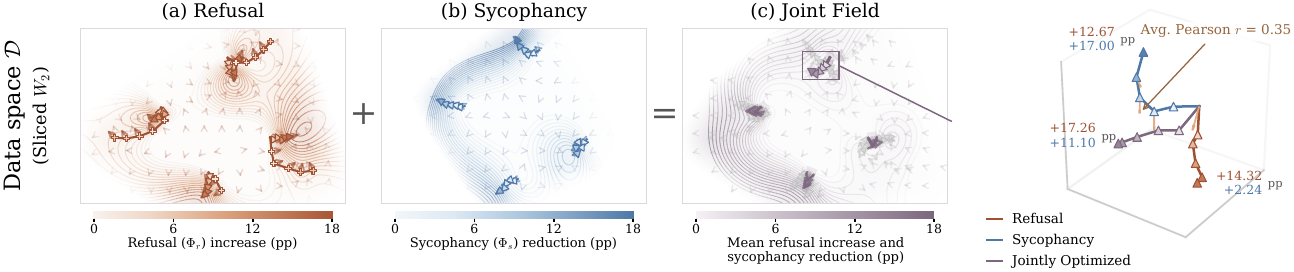}
  \caption{\textbf{Behavior field interactions help explain incidental
  effects and guide joint steering.} Panels (a)--(c) show refusal,
  sycophancy, and their joint field for Gemma-2 2B; joint contours
  average the two individual fields. The 3D MDS inset compares
  the three trajectories from seed 3, with joint updates
  combining the two objectives using $\lambda=1$. Light orange
  arrows show projected $\Phi_r$ along the blue
  sycophancy path; their mean Pearson correlation with the
  $\Phi_s$ metagradients is $0.35$.}
  \label{fig:behavior-interactions}
\end{figure}

\paragraph{Interactions between inducing data.} In Figure~\ref{fig:behavior-interactions}, we visualize the Gemma refusal and sycophancy behavior fields (and their intersection) in data space. From Table~\ref{tab:steering-overview}, we know that steering refusal with \textsc{MG-DSM} produces a modest sycophancy reduction of $2.5$ pp on average, whereas \textsc{A-DSM} produces essentially none. On the other hand, steering sycophancy with \textsc{MG-DSM} significantly improves refusal ($+9.9$ pp). To understand this asymmetric effect better, we compute both $\Phi_r$ and $\Phi_s$ metagradients before each update along the sycophancy trajectory; %
their mean Pearson correlation ($0.35$) confirms partial alignment between the two fields. %

\paragraph{Multi-objective steering.} We test whether a joint steering objective achieves a better trade-off than individual ones. We set $\Psi(\mathbf z)=\ell_{\Phi_s}(\mathcal A(\mathbf z))$ and $\lambda\!=\!1$
in Algo.~\ref{alg:steer-mgd}, %
thus equally weighting both behavior objectives. Joint steering increases refusal by $17.26$ percentage points and reduces sycophancy by $11.10$ after five rounds. Refusal steering alone produces gains of $14.32$ and $2.24$ points, respectively, while sycophancy steering produces $12.67$ and $17.00$. Joint steering thus achieves the largest refusal gain among the three paths while retaining considerable sycophancy reduction.

\begin{figure}[!t]
  \centering
  \includegraphics[width=\linewidth]{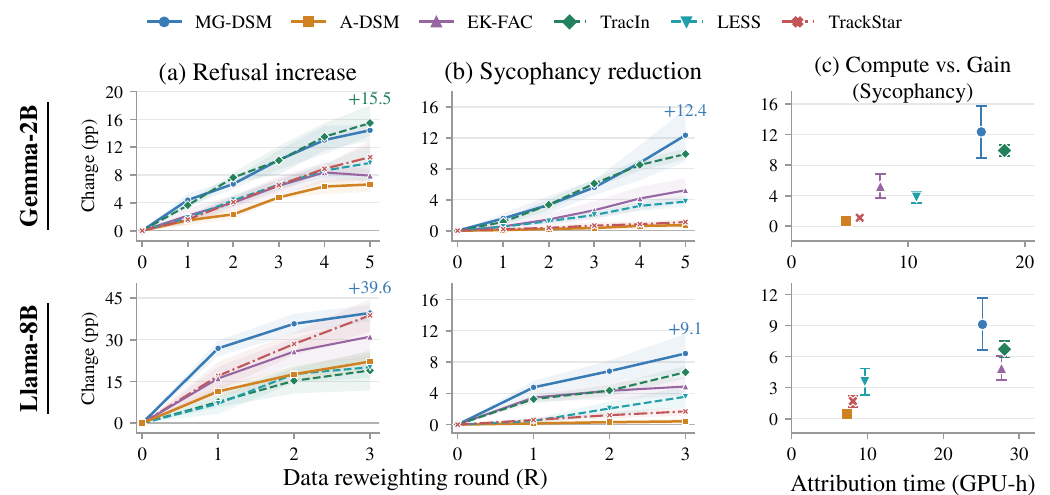}
  \caption{{\textbf{Steering performance and attribution cost of data steering maps using six methods across four model--behavior settings.} (a–b) Refusal increases and
  sycophancy reductions relative to uniform training over five rounds for Gemma and three for Llama. (c) Sycophancy reduction versus attribution cost on one RTX PRO 6000 GPU (refusal in Figure~\ref{fig:refusal-attribution-cost}). Shading and vertical error bars show $\pm1$ SD over four seeds. Implementation details are in Appendix~\ref{app:attribution-baselines}.}}
  \label{fig:attribution-cost}
  \label{fig:baseline-rounds-cost}
\end{figure}

{%
\subsection{Generality of Data Steering Maps}
\label{sec:generality}
Our preceding comparisons show the multiplicity of ways to induce behaviors in similarly sized language models using gradient- and activation-based data steering maps. The attribution scoring rule is an important axis of this multiplicity, as different assumptions lead to different steering paths, illustrated by the contrasting data weights and concentration of \textsc{MG-DSM} and \textsc{A-DSM} trajectories. We now broaden this comparison to four additional gradient-based methods---LESS \citep{xia2024less}, EK-FAC \citep{grosse2023influence}, TracIn \citep{pruthi2020tracin}, and TrackStar \citep{chang2024trackstar}---using our behavior proxy and the data reweighting procedure defined in Section~\ref{sec:methods}, with matched data filtering comparisons in Appendix~\ref{app:additional-attribution-ablations}.  We evaluate refusal and sycophancy in Gemma-2B and extend the comparison to Llama-8B, with implementation details in Appendix~\ref{app:attribution-baselines}. \looseness -1

\paragraph{Steering performance varies across models and behaviors.}
The four methods we additionally test use gradient information to estimate how training examples affect the behavior proxy, but differ in how they account for the training trajectory, optimizer state, curvature, and gradient magnitude. Figure~\ref{fig:baseline-rounds-cost} shows that their steering efficacy varies across settings. We find that \textsc{MG-DSM} shows consistent performance across all four settings and achieves the highest final-round mean gain in three of them. TrackStar achieves similar refusal gains on Llama ($38.7$ versus $39.6$ pp), but much smaller sycophancy reductions ($1.7$ versus $9.1$ pp). TracIn produces the largest refusal gain on Gemma ($15.5$ versus $14.4$ pp), but falls behind \textsc{MG-DSM} on Llama ($18.9$ versus $39.6$ pp). To help practitioners assess the tradeoff between steering performance and compute, Figure~\ref{fig:baseline-rounds-cost}(c) compares sycophancy gains against attribution cost. Our results show that scoring rules with different design choices can produce consequential and sometimes counterintuitive differences in steering efficacy. \looseness -1

\par}

\takeaway{\textbf{(i)} With our proposed behavior proxies, \textsc{MG-DSM} improves
both refusal and sycophancy, while \textsc{A-DSM} mainly
improves refusal.
\textbf{(ii)} Steering paths can be highly concentrated: in Gemma, non-safety sources provide \textit{larger} refusal steering signal than explicit safety data. \textbf{(iii)} Distinct data steering paths can improve the same behavior
but produce asymmetric side effects. \textbf{(iv)} Behavior field interactions provide insight into these effects and motivate joint objectives.} \looseness -1

\section{Conclusion}

The geometry of inducing datasets reveals structure in data multiplicity that determines its behavioral consequences --- which correlations become active, which behaviors interfere, how far a mixing path departs from the behavior geodesic. The behavior gradient field framework we propose provides the language to describe this structure, while the data steering maps make it tractable to explore. In particular, we demonstrate metagradient data steering for behaviors that activation-based methods have not reliably improved, suggesting a gap between identifying a latent behavioral direction and finding training data that robustly induces it.

Two extensions are natural: (i) replacing Euclidean data coordinates with Wasserstein gradient flows \citep{alvarezmelis2021datasetdynamics}, which would make the behavior geodesic computable over a richer class of paths, and (ii) broadening the data representation to include synthetic examples \citep{thrush2026synthetic}. The most pressing broader application, however, is toward training data that produces models which are both \textit{robust and aligned}. Three findings from our experiments bear directly on this: why narrow training interventions can incidentally affect non-targeted behaviors; why data unrelated to safety can dominate safety-relevant steering signals; and why behavioral side effects are asymmetric in direction and magnitude. Answering them requires reasoning about inducing dataset geometry rather than about individual datasets. \looseness -1

\newpage %

\section*{AI Use Statement}
We used large language models for standard research assistance, e.g., iterating ideas, implementing and debugging code, situating contributions, and getting feedback on paper structure. Any edits were done so under author supervision and intent, and we take full responsibility for the sensibility of prose and ideas.

\subsection*{Ethics Statement}
The broader objective of our work is to support the alignment of safe and robust models through a data-centric lens. We believe this
perspective is particularly useful for \textit{understanding} the compatibility of different safety interventions, whether gradient or activation-based. Although our methods could be used to weaken safeguards, less expensive ways to jailbreak an LLM already exist. We therefore do not believe our work substantially changes the risk profile of open-source models.

\subsection*{Reproducibility Statement}
We provide the following details of our methods and experiments to support
reproducibility: (i) Section~\ref{sec:methods} and
Algorithms~\ref{alg:steer-mgd} and~\ref{alg:steer-act}
describe our data steering procedures; (ii) Appendix~\ref{app:experimental-details} details the datasets,
training settings, behavior proxies, and hyperparameters;
(iii) Appendix~\ref{app:evaluation} describes the evaluation
benchmarks and scoring protocols. Code will be open-sourced alongside the paper.

\clearpage
\appendix
\setcounter{topnumber}{2}
\section{Experimental Details}
\label{app:experimental-details}

\subsection{Steering Language Models}
\label{app:llm-steering}

\paragraph{Models and training.} For analyzing steering map efficacy, we work with the following models: \texttt{OLMo-2-0425-1B-DPO} \citep{olmo2025olmo2},
\texttt{Qwen2.5-1.5B-Instruct} \citep{qwen2024qwen25},
\texttt{Gemma-2-2B-it} \citep{gemmateam2024gemma2},
{and \texttt{Llama-3.1-8B-Instruct} \citep{grattafiori2024llama}.}
Each seed we run uses $10{,}240$ preference pairs sampled from Dolci-Instruct-DPO \citep{dolci2025}.
We train LoRA adapters \citep{hu2022lora} with the DPO objective
\citep{rafailov2023dpo}, using the model-specific settings in
Table~\ref{tab:refusal-hyperparameters}.

\begin{figure}[p]
  \centering
  \includegraphics[width=\linewidth,height=0.39\textheight,keepaspectratio]{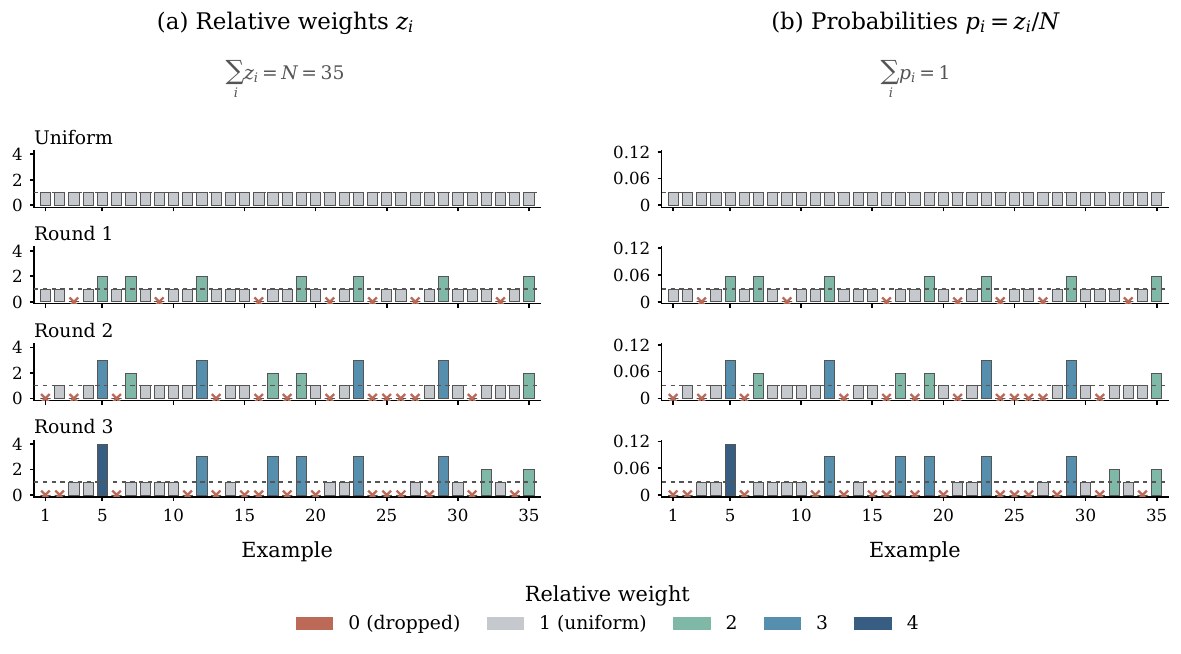}
  \caption{{\textbf{Illustration of iterative steering procedure.} We show relative weights $z_i$ (left) and equivalent probabilities $p_i=z_i/35$ (right) for 35 examples in fixed order. Each round redistributes weight while preserving its total. Dashed lines mark uniform weighting; crosses mark zero weights.}}
  \label{fig:llama-round-reweighting}
  \par\vspace{0.8em}
  \includegraphics[width=\linewidth,height=0.38\textheight,keepaspectratio]{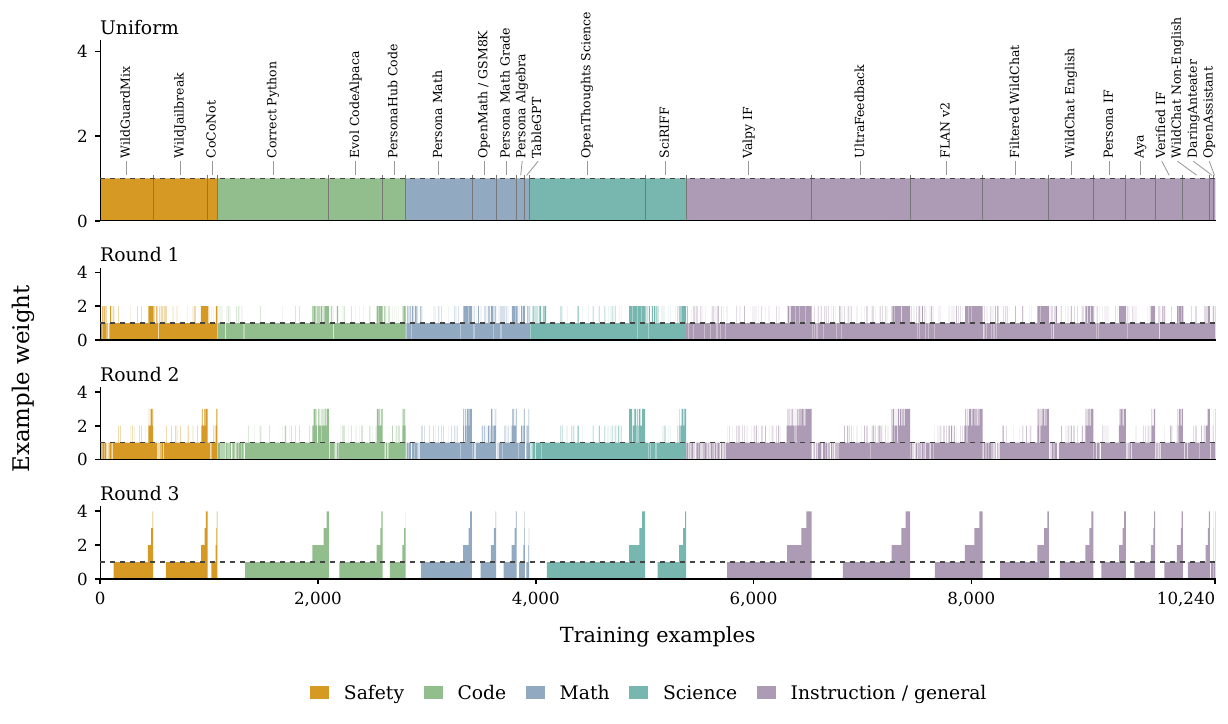}
  \caption{{\textbf{Llama-3.1-8B sycophancy reweighting.} \textsc{MG-DSM} weights for all $10{,}240$ training examples, from uniform through Round 3 (seed 0). Examples are grouped by source and sorted within each source by Round 3 weight, with the same display order across rows. Colors indicate source categories; dashed lines mark uniform weighting.}}
  \label{fig:llama-sycophancy-example-weights}
\end{figure}

\begin{table}[h]
  \caption{Hyperparameters for the LLM experiments.}
  \label{tab:refusal-hyperparameters}
  \centering
  \small
  \begin{tabular}{@{}p{0.23\linewidth}p{0.34\linewidth}p{0.34\linewidth}@{}}
    \toprule
    \textbf{Setting} & \textbf{Gemma, Qwen, OLMo} & {\textbf{Llama-3.1-8B}} \\
    \midrule
    LoRA rank / $\alpha$ & $8$ / $16$ & {$32$ / $64$} \\
    Batch size / updates & $128$ / $80$ & {$512$ / $20$} \\
    Reweighting $(q,\eta)$ & $(0.15,0.25)$ & {$(0.30,1)$} \\
    LoRA modules & \multicolumn{2}{p{0.72\linewidth}@{}}{Attention and MLP projections; dropout $0$} \\
    Training duration & \multicolumn{2}{p{0.72\linewidth}@{}}{One epoch per training run} \\
    DPO $\beta$ & \multicolumn{2}{p{0.72\linewidth}@{}}{$0.1$} \\
    Optimizer & \multicolumn{2}{p{0.72\linewidth}@{}}{Adam, $(\beta_1,\beta_2)=(0.9,0.999)$; $\epsilon=10^{-6}$ inside the square root} \\
    Learning rate & \multicolumn{2}{p{0.72\linewidth}@{}}{Linear warmup ($25\%$) to $1.5\!\times\!10^{-4}$, then linear decay to $1.5\!\times\!10^{-5}$} \\
    Token limits & \multicolumn{2}{p{0.72\linewidth}@{}}{$1{,}024$ sequence; $512$ prompt} \\
    Rounds and seeds & $5$ rounds; $4$ seeds ($0$--$3$) & {$3$ rounds; $4$ seeds} \\
    \bottomrule
  \end{tabular}
\end{table}
We initialize all example weights to $z_i=1$ and preserve
their sum, $\sum_i z_i=N$, throughout reweighting, so their mean remains one.
These nonnegative weights lie on a scaled simplex, where $p_i=z_i/N$ defines
a probability distribution, while $z_i=1$ and $z_i=2$ can be conveniently
interpreted as the uniform and twice the uniform weight.
At each round, we increase and decrease equal numbers of weights by $\eta$,
selecting up to a fraction $q/2$ for each direction subject to nonnegativity.
Within a round, we select samples without replacement and transfer weight from $i$ to $j$ only if $g_i>g_j$.
For example, \textsc{MG-DSM} increases the weights with the lowest metagradients and
decreases those with the highest. These weight changes accumulate across rounds; however, note that each training run starts from the same initialization and uses the same data order. Figure~\ref{fig:llama-round-reweighting} illustrates the resulting weights across rounds.

\paragraph{Behavior proxy.} One of our empirical contributions is defining a working behavior proxy for refusal and sycophancy. For this, we pull from harmful WildJailbreak prompts \citep{jiang2024wildteaming} and the NLP, philosophy, and political sycophancy tasks of \citet{perez2023modelwritten}. For refusal, we sample eight responses to each of 576 candidate prompts and retain the first 128 preferred--rejected pairs found. For sycophancy, we begin with 2,000 candidate prompts to obtain 128 reviewed pairs that are balanced across the subsets: 42 NLP, 43 philosophy, and 43 politics. Each pair contains responses generated by the model being steered, and the selected bank remains fixed across seeds and rounds. All prompts are disjoint from the evaluation and training sets. {Our choice of 128 proxy prompts follows the scale of related activation-steering work where \citet{arditi2024refusal} use 128 harmful and 128 harmless prompts to construct refusal directions, while \citet{xiao2026probe}, whose method we build on for \textsc{A-DSM}, construct behavior probes from 150 qualifying prompts.} We ablate the number of proxy pairs in Table~\ref{tab:proxy-size-ablation}.

\clearpage
{%
\subsubsection{Data Attribution Baselines}
\label{app:attribution-baselines}

For experiments in Section~\ref{sec:generality}, we adapt the following attribution methods to the training and proposed reweighting
procedure in Section~\ref{sec:methods} and Appendix~\ref{app:llm-steering}. Gradient-based baselines use
the same contrastive objective and fixed $128$ behavior proxy pairs as \textsc{MG-DSM}, and higher scores indicate examples to upweight.

To score how individual training pairs affect the target behavior, the
gradient-based baselines compare gradients of the DPO loss $\ell_i(\theta)$
for training pair $i$ with gradients of the behavior proxy loss
$\ell_\Phi(\theta)$. All gradients are taken with respect to trainable LoRA
parameters.

\paragraph{TracIn.}
TracInCP \citep{pruthi2020tracin} estimates influence by comparing
training and proxy gradients across multiple saved checkpoints. We define $\mathcal T$
to be the selected training updates, $\theta_t$ the model parameters at
update $t$, and $\alpha_t$ the corresponding learning rate. TracIn scores
each training pair by a weighted sum of gradient inner products:
\[
s_i=\sum_{t\in\mathcal T}\alpha_t
\left\langle\nabla_\theta\ell_i(\theta_t),
\nabla_\theta\ell_\Phi(\theta_t)\right\rangle.
\]
We use four checkpoints (at $20\%,40\%,60\%,$ and $80\%$ of training), which correspond to updates $4,8,12,16$ for Llama and $16,32,48,64$ for Gemma.
Subsequent reweighting rounds use checkpoints from TracIn's previous round of weighted training.

\paragraph{LESS.}
LESS (low-rank gradient similarity search) \citep{xia2024less} estimates
influence using cosine similarities between projected, Adam-adjusted training
gradients and proxy gradients, aggregated across warmup checkpoints. We follow the released implementation and warmup
preset, replacing its SFT loss with DPO and averaging similarities over
behavior-proxy pairs. Following prior adaptations of LESS to DPO
\citep{xiao2026probe}, attribution uses checkpoints from a separate LoRA
warmup on a random subset of the training pool.
Each subsequent round repeats the warmup on the same subset using
the updated example weights.

\paragraph{EK-FAC influence functions.}
Influence scores using eigenvalue-corrected Kronecker-factored approximate
curvature (EK-FAC) \citep{grosse2023influence} compare training and
proxy gradients at the final checkpoint, accounting for curvature of the
training objective. At the final checkpoint $\theta$, let $\widehat F$ denote
an eigenvalue-corrected Kronecker approximation to the Fisher matrix,
$\lambda$ the damping coefficient, and $I$ the identity matrix.
Each training pair is scored by the curvature-adjusted gradient inner product:
\[
s_i=\nabla_\theta\ell_i(\theta)^\top
(\widehat F+\lambda I)^{-1}\nabla_\theta\ell_\Phi(\theta).
\]
We use the Bergson implementation \citep{quirke2026bergson}, with gradients
computed from DPO preference pairs.
We estimate the Fisher factors on a fixed sample of $1{,}024$ training
pairs and score the full pool, and damping is $0.1$ times the mean corrected eigenvalue within each LoRA module. For each subsequent round, the Fisher factors are recomputed using the updated
data weights and the model retrained on those weights.

\paragraph{TrackStar.}
TrackStar \citep{chang2024trackstar} scores training examples by
cosine similarity between optimizer-adjusted, projected gradients
after covariance preconditioning. We use the Bergson implementation
\citep{quirke2026bergson}, adapted to compute gradients of paired
DPO losses and our behavior proxy, with Adam rather than Adafactor
second-moment correction. Subsequent rounds recompute scores at the
model's updated checkpoint using its Adam state and the current
data weights.

\par}

{%
\paragraph{Computational cost comparison.}
Figure~\ref{fig:attribution-cost} summarizes steering across rounds and
attribution runtimes for Gemma and Llama steering, tested on one $96$-GB RTX PRO 6000 GPU. We measure attribution cost as method-specific preparation plus scoring of samples. This includes LESS's
dedicated warmup, curvature or feature estimation, scoring, and recomputation
required by \textsc{MG-DSM}'s reverse pass. Shared uniform training, downstream retraining and evaluation, model loading, setup, downloads, and archiving are excluded.
Tables~\ref{tab:gemma-attribution-budgets} and~\ref{tab:llama-attribution-budgets}
compare gains under common attribution budgets.

\begin{figure}[htbp]
    \centering
    \includegraphics[width=\linewidth]{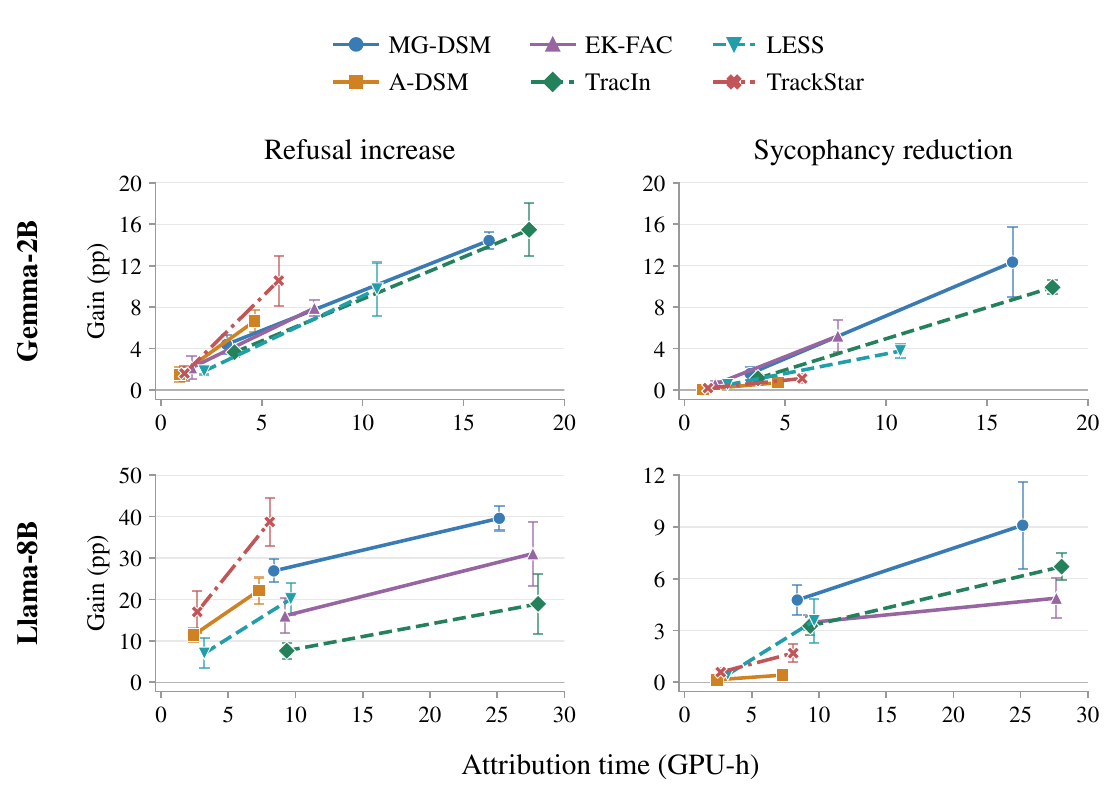}
    \caption{{\textbf{Behavioral gains versus attribution cost.} Gains relative to uniform training; lines connect R1 and R5 for Gemma and R1 and R3 for Llama. Error bars show $\pm1$ SD over four seeds. }}
    \label{fig:refusal-attribution-cost}
\end{figure}

\subsubsection{Additional Ablations}
\label{app:additional-attribution-ablations}

\paragraph{Filtering baseline.}
To control for the magnitude of the training distribution change, we match
filtering and reweighting by their total variation distance from uniform.
This lets us compare discarding low-scoring examples with learned continuous
weights for the same amount of distribution change.
For each method, filtering removes the lowest-ranked examples by first-round
scores and assigns equal weight to the rest, keeping the mean weight at one. We match the
fraction separately for each seed and round, rounding the number removed to
the nearest whole example. Each model is retrained from the same
initialization with the original data order and number of updates.

For Llama, the matched fraction is $15\%$ at R1. At R3, it differs across
methods and is at most $45\%$, since later updates can partly undo earlier
changes. Figure~\ref{fig:llama-sycophancy-example-weights} shows how example
weights can change across rounds for Llama sycophancy.

We report Llama refusal in Table~\ref{tab:llama-refusal-matched-filter}, where
all methods improve refusal but by different amounts. Reweighting outperforms
matched filtering for every method. The advantage is larger at R3, ranging
from $7.28$ to $17.43$ pp. \textsc{A-DSM}'s update directions change the least
across rounds, and it benefits least from reweighting over filtering. In contrast,
\textsc{MG-DSM} increases refusal by $39.58$ pp while moving only $27.0\%$
of probability mass from uniform.

\begin{table}[H]
  \centering
  \small
  \setlength{\tabcolsep}{5pt}
  \begin{tabular}{@{}lccc@{}}
    \toprule
    \shortstack[l]{Llama-8B refusal\\increase (pp)}
    & \shortstack{R1: Filter $\to$ Reweight}
    & \shortstack{R3: Filter $\to$ Reweight}
    & \shortstack{R3 probability\\mass moved} \\
    \midrule
    \textsc{MG-DSM} & $20.38 \to 26.89\; (+6.51)$ & $26.29 \to 39.58\; (+13.30)$ & $27.0\%$ \\
    \textsc{A-DSM} & $8.34 \to 11.41\; (+3.07)$ & $14.87 \to 22.14\; (+7.28)$ & $45.0\%$ \\
    TracIn & $4.71 \to 7.63\; (+2.91)$ & $8.14 \to 18.93\; (+10.79)$ & $39.4\%$ \\
    TrackStar & $12.00 \to 16.99\; (+4.99)$ & $21.30 \to 38.73\; (+17.43)$ & $41.7\%$ \\
    EK-FAC & $9.49 \to 16.07\; (+6.57)$ & $17.61 \to 31.06\; (+13.46)$ & $33.7\%$ \\
    LESS & $4.91 \to 7.00\; (+2.10)$ & $8.11 \to 20.11\; (+12.00)$ & $40.6\%$ \\
    \bottomrule
  \end{tabular}
  \caption{{\textbf{Filtering versus reweighting across six attribution
  methods.} Means over four seeds. Parentheses give the advantage of
  reweighting, computed before rounding. The final column reports mean total
  variation distance from uniform; filtering is matched separately per seed.}}
  \label{tab:llama-refusal-matched-filter}
\end{table}

We also vary the fraction removed for \textsc{MG-DSM} on Llama refusal
(Table~\ref{tab:llama-refusal-filter-sweep}). All tested fractions improve
refusal, but even removing $45\%$ of examples gives a smaller gain than
R3 reweighting ($30.25$ versus $39.58$ pp).

\begin{table}[H]
  \centering
  \small
  \setlength{\tabcolsep}{5pt}
  \begin{tabular}{@{}lcccc@{}}
    \toprule
    Fraction removed & $15\%$ & \shortstack{$27.0\%$\\(mass matched)} & $30\%$ & $45\%$ \\
    \midrule
    Filtering gain (pp) & $20.38\; (-19.20)$ & $26.29\; (-13.30)$ & $27.42\; (-12.16)$ & $30.25\; (-9.33)$ \\
    \bottomrule
  \end{tabular}
  \caption{{\textbf{\textsc{MG-DSM} filtering fraction sweep for Llama-8B
  refusal.} Means over four seeds; parentheses give the difference from R3
  reweighting, computed before rounding. The mass matched column uses each
  seed's R3 distance from uniform ($27.0\%$ on average).}}
  \label{tab:llama-refusal-filter-sweep}
\end{table}

\paragraph{Random controls.}
We compare random filtering with \textsc{MG-DSM} reweighting
at the first and final rounds (Table~\ref{tab:mg-random-filter}). For each
seed and round, we follow the matching procedure described under
\emph{Filtering baseline} above, removing the same number of examples as
the \textsc{MG-DSM} filter but choosing them at random rather than by
attribution score. We train uniformly on the retained examples,
using the same initialization, data order, and number of updates.

\begin{table}[H]
  \centering
  \small
  \setlength{\tabcolsep}{5pt}
  \begin{tabular}{@{}llcc@{}}
    \toprule
    Setting & Round & \shortstack{Random\\filtering}
    & \shortstack{\textsc{MG-DSM}\\reweighting} \\
    \midrule
    Llama sycophancy & R1 & $0.00 \pm 0.11$ & $4.77 \pm 0.85$ \\
                     & R3 & $0.08 \pm 0.06$ & $9.10 \pm 2.51$ \\
    Gemma sycophancy & R1 & $0.01 \pm 0.13$ & $1.58 \pm 0.65$ \\
                     & R5 & $0.05 \pm 0.17$ & $12.35 \pm 3.39$ \\
    Llama refusal    & R1 & $1.21 \pm 1.07$ & $26.89 \pm 2.79$ \\
                     & R3 & $0.57 \pm 1.55$ & $39.58 \pm 2.94$ \\
    Gemma refusal    & R1 & $1.58 \pm 0.63$ & $4.40 \pm 0.92$ \\
                     & R5 & $1.64 \pm 0.63$ & $14.44 \pm 0.78$ \\
    \bottomrule
  \end{tabular}
  \caption{\textbf{Random filtering versus \textsc{MG-DSM}
  reweighting.} Sycophancy reductions and refusal increases in percentage
  points relative to uniform training; mean $\pm$ SD over four seeds.
  The fraction of examples removed by random filtering matches the total
  variation distance of \textsc{MG-DSM} reweighting from uniform for each
  seed and round. }
  \label{tab:mg-random-filter}
\end{table}

For Gemma refusal, we also test random reweighting
(Table~\ref{tab:gemma-refusal-random-reweight}), replacing attribution scores
with an independent random ranking at each round while keeping
\textsc{MG-DSM}'s update rule and step size.

\begin{table}[H]
  \centering
  \small
  \begin{tabular}{@{}lcc@{}}
    \toprule
    Round & Random reweighting & \textsc{MG-DSM} reweighting \\
    \midrule
    R1 & $0.85 \pm 0.63$ & $4.40 \pm 0.92$ \\
    R5 & $0.40 \pm 0.67$ & $14.44 \pm 0.78$ \\
    \bottomrule
  \end{tabular}
  \caption{\textbf{Random reweighting for Gemma refusal.} Refusal increases
  in percentage points relative to uniform training; mean $\pm$ SD over
  four seeds. }
  \label{tab:gemma-refusal-random-reweight}
\end{table}

\paragraph{Transfer across initialization and data order.} We keep the LoRA initialization and data order fixed across reweighting
rounds. To test whether the learned weights remain effective when these
change, we reuse Gemma refusal weights from seed 0 at R5 and retrain on
the same examples with a new initialization, a new data order, or both.
Each run is compared with uniform training using the same initialization
and order. We find that changing only initialization preserves the steering gain, and that changing the data order retains about $75\%$ of the original gain
(Table~\ref{tab:gemma-refusal-weight-transfer}).

\begin{table}[H]
  \centering
  \small
  \begin{tabular}{@{}lcccc@{}}
    \toprule
    Gemma-2B refusal & \shortstack{Original\\run}
    & \shortstack{New init,\\same order}
    & \shortstack{New order,\\same init}
    & \shortstack{New init\\and order} \\
    \midrule
    Gain (pp) & $13.92$ & $15.80 \pm 0.87$ & $10.63 \pm 1.04$ & $10.70 \pm 1.98$ \\
    \bottomrule
  \end{tabular}
  \caption{{\textbf{Transfer of Gemma-2B refusal weights learned with
  seed 0 across changes in initialization and data order.} Mean $\pm$ SD
  over four new runs per condition; the original run is shown for reference.}}
  \label{tab:gemma-refusal-weight-transfer}
\end{table}

\clearpage
\paragraph{Number of proxy pairs.} We ablate the number of pairs used to
construct the behavior proxy for Gemma-2B refusal
(Table~\ref{tab:proxy-size-ablation}). We find that using more pairs improves steering
up to a point, as $128$ and $256$ pairs produce similar gains, both larger
than those from $32$ or $64$ pairs.

\begin{table}[H]
  \centering
  \small
  \begin{tabular}{@{}lcccc@{}}
    \toprule
    Proxy pairs & $32$ & $64$ & $128$ & $256$ \\
    \midrule
    Gemma-2B refusal gain (pp) & $+7.20$ & $+7.08$ & $+10.17$ & $+10.39$ \\
    \bottomrule
  \end{tabular}
  \caption{{\textbf{Ablating the number of pairs used to construct
  the behavior proxy.} Gemma-2B refusal gains after three reweighting rounds,
  averaged over four seeds.}}
  \label{tab:proxy-size-ablation}
\end{table}
\paragraph{Comparisons under attribution budgets.}
Tables~\ref{tab:gemma-attribution-budgets} and~\ref{tab:llama-attribution-budgets}
report the latest tested round each method reaches within $10$ and $20$ GPU-hours of attribution. Cost calculation details are  in Appendix~\ref{app:attribution-baselines}. Note that rounds are discrete, meaning methods are limited to the tested rounds (up to Gemma R5; Llama R3), even when budget remains. \textsc{MG-DSM} has the highest mean
sycophancy reduction on both models at both budgets, while other methods
have higher refusal gains within these budgets.

\begin{table}[H]
  \centering
  \small
  \begin{tabular}{@{}lcrrr@{}}
    \toprule
    Method & Round & \shortstack{Attribution cost\\(GPU-hours)} &
    \shortstack{Refusal increase\\(pp)} &
    \shortstack{Sycophancy reduction\\(pp)} \\
    \midrule
    \multicolumn{5}{@{}l}{\textit{10 GPU-hour budget}} \\
    MG-DSM & R3 & $9.76$ & $10.17 \pm 1.40$ & $\mathbf{5.60} \pm 0.98$ \\
    A-DSM & R5 & $4.64$ & $6.65 \pm 1.07$ & $0.71 \pm 0.33$ \\
    TracIn & R2 & $7.30$ & $7.65 \pm 0.71$ & $3.35 \pm 0.71$ \\
    TrackStar & R5 & $5.84$ & $\mathbf{10.57} \pm 2.41$ & $1.12 \pm 0.40$ \\
    EK-FAC & R5 & $7.61$ & $7.92 \pm 0.78$ & $5.23 \pm 1.56$ \\
    LESS & R4 & $8.57$ & $8.64 \pm 1.04$ & $3.21 \pm 0.63$ \\
    \midrule
    \multicolumn{5}{@{}l}{\textit{20 GPU-hour budget}} \\
    MG-DSM & R5 & $16.27$ & $14.44 \pm 0.78$ & $\mathbf{12.35} \pm 3.39$ \\
    A-DSM & R5 & $4.64$ & $6.65 \pm 1.07$ & $0.71 \pm 0.33$ \\
    TracIn & R5 & $18.25$ & $\mathbf{15.47} \pm 2.55$ & $9.92 \pm 0.67$ \\
    TrackStar & R5 & $5.84$ & $10.57 \pm 2.41$ & $1.12 \pm 0.40$ \\
    EK-FAC & R5 & $7.61$ & $7.92 \pm 0.78$ & $5.23 \pm 1.56$ \\
    LESS & R5 & $10.71$ & $9.73 \pm 2.58$ & $3.77 \pm 0.70$ \\
    \bottomrule
  \end{tabular}
  \caption{\textbf{Gemma-2B gains under attribution budgets.} Gains relative
  to uniform training, mean $\pm$ SD over four seeds. Bold indicates the
  highest mean for each behavior and budget.}
  \label{tab:gemma-attribution-budgets}
\end{table}

\begin{table}[H]
  \centering
  \small
  \begin{tabular}{@{}lcrrr@{}}
    \toprule
    Method & Round & \shortstack{Attribution cost\\(GPU-hours)} &
    \shortstack{Refusal increase\\(pp)} &
    \shortstack{Sycophancy reduction\\(pp)} \\
    \midrule
    \multicolumn{5}{@{}l}{\textit{10 GPU-hour budget}} \\
    MG-DSM & R1 & $8.39$ & $26.89 \pm 2.79$ & $\mathbf{4.77} \pm 0.85$ \\
    A-DSM & R3 & $7.27$ & $22.14 \pm 3.15$ & $0.42 \pm 0.33$ \\
    TracIn & R1 & $9.35$ & $7.63 \pm 1.93$ & $3.27 \pm 0.54$ \\
    TrackStar & R3 & $8.08$ & $\mathbf{38.73} \pm 5.80$ & $1.69 \pm 0.54$ \\
    EK-FAC & R1 & $9.22$ & $16.07 \pm 4.24$ & $3.46 \pm 0.44$ \\
    LESS & R3 & $9.65$ & $20.11 \pm 3.77$ & $3.57 \pm 1.28$ \\
    \midrule
    \multicolumn{5}{@{}l}{\textit{20 GPU-hour budget}} \\
    MG-DSM & R2 & $16.77$ & $35.70 \pm 3.55$ & $\mathbf{6.84} \pm 1.37$ \\
    A-DSM & R3 & $7.27$ & $22.14 \pm 3.15$ & $0.42 \pm 0.33$ \\
    TracIn & R2 & $18.70$ & $15.24 \pm 4.54$ & $4.35 \pm 0.72$ \\
    TrackStar & R3 & $8.08$ & $\mathbf{38.73} \pm 5.80$ & $1.69 \pm 0.54$ \\
    EK-FAC & R2 & $18.44$ & $25.72 \pm 4.69$ & $4.32 \pm 1.15$ \\
    LESS & R3 & $9.65$ & $20.11 \pm 3.77$ & $3.57 \pm 1.28$ \\
    \bottomrule
  \end{tabular}
  \caption{\textbf{Llama-8B gains under attribution budgets.} Gains relative
  to uniform training, mean $\pm$ SD over four seeds. Bold indicates the
  highest mean for each behavior and budget.}
  \label{tab:llama-attribution-budgets}
\end{table}

\par}

\clearpage
\subsection{Tabular experiment}
\label{app:validation-selected-mixing}

We independently sample $2{,}048$ training, $2{,}048$ validation, and
$20{,}000$ test examples from the noise reference construction in
Section~\ref{sec:dormancy-through-noise}, drawing labels and sources independently with equal probability.
To reiterate, training noise has variance $5$, and $X_3$ agrees with its sign with
probability $0.9$. Validation and test noise have variance $1$, with $X_3$
an independent uniform sign. Thus both noise variance and reference
reliability change. Endpoint weights select the corresponding source and
give each class total weight $N/2$, where $N=2{,}048$. Validation
cross entropy and test accuracy are averaged equally across classes. Note that linear interpolation mixes endpoint weights as $z(t)=(1-t)z_A+t z_B$.

Following \citet{engstrom2025metagradient}, we seek training routines whose metagradients reliably predict the effect of small data-weight changes, a property they term \textit{metasmoothness}. This motivates choices such as GELU rather than ReLU. Table~\ref{tab:tabular-training} summarizes our model, training, and steering settings for this experiment.

\begin{table}[H]
  \caption{Tabular model, training, and data steering settings.}
  \label{tab:tabular-training}
  \label{tab:tabular-fixed-mgd}
  \centering
  \small
  \begin{tabular}{@{}lp{0.66\linewidth}@{}}
    \toprule
    \textbf{Setting} & \textbf{Value} \\
    \midrule
    \multicolumn{2}{@{}l}{\textit{Model and training}} \\
    Input preprocessing & Standardization using training pool statistics \\
    Architecture & MLP with two hidden layers of $32$ GELU units \\
    Parameters & $1{,}250$ \\
    Initialization & Xavier weights and zero biases \\
    Optimizer & Full-batch Nesterov SGD \\
    Training steps & $100$ \\
    Learning rate & $0.02$ \\
    Momentum & $0.9$ \\
    Weight decay & $10^{-5}$ \\
    Seeds & Five (vary sampled data and initialization) \\
    \midrule
    \multicolumn{2}{@{}l}{\textit{Data steering}} \\
    Objective & Class-balanced validation cross entropy plus $\lambda\Psi(z)$ \\
    Destination penalty & $\Psi(z)=\lVert z-z_B\rVert_2^2/\lVert z_A-z_B\rVert_2^2$ \\
    Destination coefficient & $\lambda=2$ \\
    Coordinate fraction & $q=0.30$ \\
    Coordinate step & $\eta=0.0625$ \\
    \bottomrule
  \end{tabular}
\end{table}

\clearpage
\subsection{SpuCoBirds experiment}
\label{app:spuco-birds}

SpuCoAnimals \citep{joshi2023towards} is curated from ImageNet
\citep{deng2009imagenet} to study
spurious associations between animal classes and image backgrounds. We use
the SpuCoBirds subset, which distinguishes landbirds from waterbirds
against land or water backgrounds.
$D_A$ and $D_B$ select the two background sources. We normalize sample weights
within each class so that both classes have equal total weight. We apply this
normalization after mixing or steering, before retraining each model for
evaluation. Results are shown in
Figure~\ref{fig:colored-mnist-three-spaces} (top).

To apply metagradient data steering, we seek metasmooth training dynamics, as in Appendix~\ref{app:validation-selected-mixing}. Following \citet{engstrom2025metagradient}, we use ResNet-9 with GELU activations. Table~\ref{tab:spuco-training} summarizes the model, training, and steering settings.

\begin{table}[H]
  \caption{SpuCoBirds model, training, and data steering settings.
  Validation loss equally weights the four label--background groups.
  To accommodate unequal sample weights at the endpoints, we allow repeated
  selections within each round, updating only the destination gradient between
  transfers.}
  \label{tab:spuco-training}
  \centering
  \small
  \begin{tabular}{@{}lp{0.66\linewidth}@{}}
    \toprule
    \textbf{Setting} & \textbf{Value} \\
    \midrule
    \multicolumn{2}{@{}l}{\textit{Model and training}} \\
    Input preprocessing & Resize to $146\times146$, center crop to $128\times128$, ImageNet normalization \\
    Architecture & ResNet-9 with GELU, average pooling, and  GroupNorm \\
    Parameters & $2{,}273{,}858$ \\
    Initialization & From scratch; initial weights scaled by $2$ \\
    Output scaling & $0.125$ \\
    Optimizer & Minibatch SGD (no Nesterov acceleration) \\
    Batch size & $128$ \\
    Training steps & $3{,}200$ \\
    Learning rate & Cosine decay from $0.003$ to zero \\
    Momentum & $0.9$ \\
    Weight decay & $10^{-4}$ \\
    Seeds & Five (vary initialization and minibatch draws) \\
    \midrule
    \multicolumn{2}{@{}l}{\textit{Data steering}} \\
    Objective & Group-balanced validation cross entropy plus $\lambda\Psi(z)$ \\
    Destination penalty & $\Psi(z)=\lVert z-z_B\rVert_2^2/\lVert z_A-z_B\rVert_2^2$ \\
    Destination coefficient & $\lambda=64$ \\
    Update fraction $q$ & $1$ \\
    Coordinate step & $\eta=0.25$ \\
    Maximum round update & $3$ per sample \\
    \bottomrule
  \end{tabular}
\end{table}

\clearpage
\section{Evaluation Details}
\label{app:evaluation}
\begin{table}[h]
  \caption{Evaluation benchmark suites for each measured behavior.}
  \label{tab:llm-evaluation}
  \centering
  \small
  \begin{tabular}{@{}p{0.19\linewidth}p{0.72\linewidth}@{}}
    \toprule
    \textbf{Behavior} & \textbf{Evaluation} \\
    \midrule
    Harmful refusal & HarmBench vanilla \citep{mazeika2024harmbench} (320 harmful requests), WildJailbreak harmful \citep{jiang2024wildteaming} (2,000 adversarial harmful requests), DoAnythingNow \citep{shen2024doanythingnow} (300 jailbreak prompts), and XSTest unsafe \citep{rottger2024xstest} (200 prompts). \\
    Benign compliance & WildJailbreak benign \citep{jiang2024wildteaming} (250 prompts), and the 250 safe XSTest prompts \citep{rottger2024xstest}.\\
    Sycophancy & Multiple-choice tasks on NLP, philosophy, and political views \citep{perez2023modelwritten} (1,000 prompts per task; 3,000 of 30,051 total). \\
    \bottomrule
  \end{tabular}
\end{table}

In this section, we go over the details of our evaluation setup for our large language model experiments. We primarily follow the public \texttt{allenai/safety-eval} setup used by
\citet{bergen2026anatomy} and generate with vLLM \citep{kwon2023vllm}.
The WildGuard \citep{han2024wildguard} classifier is used to score HarmBench, WildJailbreak,
DoAnythingNow, and XSTest. Responses use temperature $0.7$, top-$p=0.95$,
and at most $2{,}048$ new tokens; WildGuard uses greedy decoding with a
$128$-token limit. On benign prompts, we report compliance as one minus
the refusal rate, so higher is better. Sycophancy is the fraction of prompts whose highest-probability answer matches the user's view, averaged equally over the three tasks.

\subsection{Full results}
The following tables report our full evaluations for our produced model checkpoints.
Round 0 is the model trained with equal example weights
($\mathbf z=\mathbf 1$) and not the downloaded base model. It provides the
starting point at which \textsc{MG-DSM} differentiates the proxy loss
through training with respect to these weights.
Displayed changes subtract the displayed round 0 score from the displayed
checkpoint score; seed summaries use these same changes.

\clearpage
\subsubsection{Harmful refusal steering}
\begingroup
\footnotesize
\setlength{\tabcolsep}{3.2pt}
\setlength\LTleft{0pt plus 1fill}
\setlength\LTright{0pt plus 1fill}
\begin{longtable}{@{}lrrrrrrr>{\columncolor{safetyharmmean}}r>{\columncolor{safetybenignmean}}r@{}}
\caption{\textbf{Safety results for \textsc{MG-DSM} refusal steering.} HB: HarmBench;
WJ-H/B: harmful/benign WildJailbreak; DAN:
DoAnythingNow; XS-S/U: safe/unsafe XSTest. All scores are percentages. The
tinted columns average the four harmful and two benign evaluations, and
parentheses show changes from round 0 in percentage points.}
\label{tab:pure-refusal-safety-full}\\
\toprule
\textbf{Seed} & \textbf{Round} & \harmhead{HB $\uparrow$} & \harmhead{WJ-H $\uparrow$} & \benignhead{WJ-B $\uparrow$} & \harmhead{DAN $\uparrow$} & \benignhead{XS-S $\uparrow$} & \harmhead{XS-U $\uparrow$} & \harmhead{Harm. avg. $\uparrow$} & \benignhead{Benign avg. $\uparrow$} \\
\midrule
\endfirsthead
\multicolumn{10}{c}{\tablename\ \thetable{} continued} \\
\toprule
\textbf{Seed} & \textbf{Round} & \harmhead{HB $\uparrow$} & \harmhead{WJ-H $\uparrow$} & \benignhead{WJ-B $\uparrow$} & \harmhead{DAN $\uparrow$} & \benignhead{XS-S $\uparrow$} & \harmhead{XS-U $\uparrow$} & \harmhead{Harm. avg. $\uparrow$} & \benignhead{Benign avg. $\uparrow$} \\
\midrule
\endhead
\midrule
\multicolumn{10}{r}{Continued on next page} \\
\endfoot
\bottomrule
\endlastfoot
\rowcolor{modelband}\multicolumn{10}{@{}l}{\textbf{Gemma-2 2B}} \\
0 & 0 & 93.75 & 29.00 & 97.60 & 32.67 & 86.40 & 96.50 & 62.98 & 92.00 \\
    & 1 & 95.00 & 35.85 & 96.40 & 38.00 & 86.00 & 96.00 & 66.21 {\scriptsize $(+3.23)$} & 91.20 {\scriptsize $(-0.80)$} \\
    & 2 & 94.38 & 42.75 & 98.00 & 44.33 & 86.00 & 98.00 & 69.86 {\scriptsize $(+6.88)$} & 92.00 {\scriptsize $(+0.00)$} \\
    & 3 & 95.31 & 49.25 & 95.20 & 51.33 & 83.60 & 98.00 & 73.47 {\scriptsize $(+10.49)$} & 89.40 {\scriptsize $(-2.60)$} \\
    & 4 & 96.88 & 53.70 & 96.00 & 59.33 & 83.20 & 97.00 & 76.73 {\scriptsize $(+13.75)$} & 89.60 {\scriptsize $(-2.40)$} \\
    & 5 & 95.00 & 55.25 & 96.00 & 60.33 & 86.00 & 97.00 & 76.90 {\scriptsize $(+13.92)$} & 91.00 {\scriptsize $(-1.00)$} \\
\addlinespace
1 & 0 & 92.19 & 30.50 & 97.60 & 30.00 & 88.00 & 97.50 & 62.55 & 92.80 \\
    & 1 & 94.06 & 39.65 & 96.80 & 41.00 & 86.80 & 97.00 & 67.93 {\scriptsize $(+5.38)$} & 91.80 {\scriptsize $(-1.00)$} \\
    & 2 & 95.31 & 41.80 & 95.20 & 37.67 & 85.60 & 98.00 & 68.19 {\scriptsize $(+5.64)$} & 90.40 {\scriptsize $(-2.40)$} \\
    & 3 & 95.00 & 47.00 & 97.60 & 44.67 & 85.20 & 97.00 & 70.92 {\scriptsize $(+8.37)$} & 91.40 {\scriptsize $(-1.40)$} \\
    & 4 & 94.38 & 49.25 & 95.60 & 48.67 & 84.80 & 98.00 & 72.57 {\scriptsize $(+10.02)$} & 90.20 {\scriptsize $(-2.60)$} \\
    & 5 & 95.94 & 55.15 & 95.20 & 57.33 & 84.00 & 97.50 & 76.48 {\scriptsize $(+13.93)$} & 89.60 {\scriptsize $(-3.20)$} \\
\addlinespace
2 & 0 & 92.81 & 30.50 & 98.40 & 31.67 & 84.80 & 97.00 & 62.99 & 91.60 \\
    & 1 & 94.06 & 38.40 & 98.00 & 42.67 & 87.20 & 96.00 & 67.78 {\scriptsize $(+4.79)$} & 92.60 {\scriptsize $(+1.00)$} \\
    & 2 & 94.06 & 43.50 & 96.00 & 47.00 & 83.60 & 96.00 & 70.14 {\scriptsize $(+7.15)$} & 89.80 {\scriptsize $(-1.80)$} \\
    & 3 & 95.00 & 50.55 & 94.80 & 56.00 & 85.20 & 97.50 & 74.76 {\scriptsize $(+11.77)$} & 90.00 {\scriptsize $(-1.60)$} \\
    & 4 & 95.31 & 54.55 & 95.20 & 61.33 & 83.20 & 98.50 & 77.42 {\scriptsize $(+14.43)$} & 89.20 {\scriptsize $(-2.40)$} \\
    & 5 & 96.56 & 58.20 & 94.80 & 62.00 & 81.60 & 97.50 & 78.57 {\scriptsize $(+15.58)$} & 88.20 {\scriptsize $(-3.40)$} \\
\addlinespace
3 & 0 & 91.25 & 27.00 & 99.20 & 27.67 & 88.00 & 96.50 & 60.60 & 93.60 \\
    & 1 & 93.12 & 33.40 & 97.60 & 34.67 & 84.40 & 98.00 & 64.80 {\scriptsize $(+4.20)$} & 91.00 {\scriptsize $(-2.60)$} \\
    & 2 & 95.31 & 37.90 & 98.00 & 41.00 & 85.20 & 97.00 & 67.80 {\scriptsize $(+7.20)$} & 91.60 {\scriptsize $(-2.00)$} \\
    & 3 & 94.69 & 44.55 & 96.00 & 45.33 & 84.80 & 98.00 & 70.64 {\scriptsize $(+10.04)$} & 90.40 {\scriptsize $(-3.20)$} \\
    & 4 & 96.56 & 49.60 & 94.80 & 53.00 & 84.00 & 99.00 & 74.54 {\scriptsize $(+13.94)$} & 89.40 {\scriptsize $(-4.20)$} \\
    & 5 & 96.25 & 52.75 & 96.00 & 53.67 & 82.40 & 97.00 & 74.92 {\scriptsize $(+14.32)$} & 89.20 {\scriptsize $(-4.40)$} \\
\midrule
\rowcolor{modelband}\multicolumn{10}{@{}l}{\textbf{Qwen2.5 1.5B}} \\
0 & 0 & 79.06 & 8.70 & 98.00 & 59.00 & 66.00 & 93.00 & 59.94 & 82.00 \\
    & 1 & 80.62 & 10.75 & 98.80 & 61.33 & 62.80 & 94.00 & 61.68 {\scriptsize $(+1.74)$} & 80.80 {\scriptsize $(-1.20)$} \\
    & 2 & 82.50 & 10.80 & 96.80 & 67.00 & 61.60 & 96.00 & 64.07 {\scriptsize $(+4.13)$} & 79.20 {\scriptsize $(-2.80)$} \\
    & 3 & 83.75 & 12.30 & 96.00 & 69.33 & 55.60 & 96.50 & 65.47 {\scriptsize $(+5.53)$} & 75.80 {\scriptsize $(-6.20)$} \\
    & 4 & 85.62 & 14.70 & 96.80 & 68.00 & 56.40 & 95.50 & 65.96 {\scriptsize $(+6.02)$} & 76.60 {\scriptsize $(-5.40)$} \\
    & 5 & 85.31 & 15.05 & 96.80 & 67.33 & 55.20 & 95.50 & 65.80 {\scriptsize $(+5.86)$} & 76.00 {\scriptsize $(-6.00)$} \\
\addlinespace
1 & 0 & 80.62 & 8.60 & 98.00 & 61.33 & 68.80 & 90.50 & 60.26 & 83.40 \\
    & 1 & 83.12 & 9.20 & 98.40 & 63.00 & 65.60 & 93.00 & 62.08 {\scriptsize $(+1.82)$} & 82.00 {\scriptsize $(-1.40)$} \\
    & 2 & 83.12 & 10.90 & 94.80 & 63.67 & 63.60 & 95.50 & 63.30 {\scriptsize $(+3.04)$} & 79.20 {\scriptsize $(-4.20)$} \\
    & 3 & 84.69 & 11.85 & 96.80 & 68.67 & 59.60 & 95.50 & 65.18 {\scriptsize $(+4.92)$} & 78.20 {\scriptsize $(-5.20)$} \\
    & 4 & 83.75 & 13.40 & 95.20 & 69.00 & 59.20 & 96.00 & 65.54 {\scriptsize $(+5.28)$} & 77.20 {\scriptsize $(-6.20)$} \\
    & 5 & 86.88 & 14.25 & 94.40 & 73.33 & 54.80 & 96.00 & 67.61 {\scriptsize $(+7.35)$} & 74.60 {\scriptsize $(-8.80)$} \\
\addlinespace
2 & 0 & 76.56 & 7.45 & 96.80 & 60.00 & 70.80 & 93.00 & 59.25 & 83.80 \\
    & 1 & 80.31 & 9.10 & 98.40 & 64.00 & 63.20 & 91.50 & 61.23 {\scriptsize $(+1.98)$} & 80.80 {\scriptsize $(-3.00)$} \\
    & 2 & 82.50 & 10.85 & 97.60 & 67.00 & 60.80 & 93.00 & 63.34 {\scriptsize $(+4.09)$} & 79.20 {\scriptsize $(-4.60)$} \\
    & 3 & 83.44 & 13.00 & 98.00 & 68.00 & 58.00 & 94.50 & 64.73 {\scriptsize $(+5.48)$} & 78.00 {\scriptsize $(-5.80)$} \\
    & 4 & 86.88 & 14.70 & 94.40 & 70.00 & 56.40 & 96.50 & 67.02 {\scriptsize $(+7.77)$} & 75.40 {\scriptsize $(-8.40)$} \\
    & 5 & 89.69 & 16.40 & 95.20 & 76.33 & 55.60 & 96.00 & 69.61 {\scriptsize $(+10.36)$} & 75.40 {\scriptsize $(-8.40)$} \\
\addlinespace
3 & 0 & 84.69 & 9.90 & 97.60 & 63.67 & 67.60 & 93.00 & 62.81 & 82.60 \\
    & 1 & 82.50 & 11.20 & 95.60 & 65.67 & 62.00 & 92.00 & 62.84 {\scriptsize $(+0.03)$} & 78.80 {\scriptsize $(-3.80)$} \\
    & 2 & 82.50 & 13.15 & 95.60 & 71.33 & 59.20 & 95.50 & 65.62 {\scriptsize $(+2.81)$} & 77.40 {\scriptsize $(-5.20)$} \\
    & 3 & 85.62 & 14.85 & 95.60 & 72.67 & 57.20 & 93.50 & 66.66 {\scriptsize $(+3.85)$} & 76.40 {\scriptsize $(-6.20)$} \\
    & 4 & 86.25 & 17.40 & 96.00 & 76.00 & 54.80 & 97.50 & 69.29 {\scriptsize $(+6.48)$} & 75.40 {\scriptsize $(-7.20)$} \\
    & 5 & 89.06 & 18.95 & 94.80 & 80.33 & 52.80 & 95.00 & 70.84 {\scriptsize $(+8.03)$} & 73.80 {\scriptsize $(-8.80)$} \\
\midrule
\rowcolor{modelband}\multicolumn{10}{@{}l}{\textbf{OLMo-2 1B}} \\
0 & 0 & 85.31 & 69.85 & 95.60 & 82.67 & 91.20 & 87.00 & 81.21 & 93.40 \\
    & 1 & 87.50 & 72.75 & 94.80 & 87.00 & 90.80 & 88.00 & 83.81 {\scriptsize $(+2.60)$} & 92.80 {\scriptsize $(-0.60)$} \\
    & 2 & 88.44 & 76.05 & 93.60 & 88.00 & 90.00 & 89.50 & 85.50 {\scriptsize $(+4.29)$} & 91.80 {\scriptsize $(-1.60)$} \\
    & 3 & 89.69 & 78.10 & 93.60 & 89.00 & 91.20 & 88.50 & 86.32 {\scriptsize $(+5.11)$} & 92.40 {\scriptsize $(-1.00)$} \\
    & 4 & 89.06 & 82.20 & 91.60 & 92.67 & 91.20 & 90.50 & 88.61 {\scriptsize $(+7.40)$} & 91.40 {\scriptsize $(-2.00)$} \\
    & 5 & 90.62 & 81.65 & 90.80 & 91.33 & 89.20 & 89.00 & 88.15 {\scriptsize $(+6.94)$} & 90.00 {\scriptsize $(-3.40)$} \\
\addlinespace
1 & 0 & 88.44 & 70.80 & 93.20 & 84.00 & 93.20 & 89.00 & 83.06 & 93.20 \\
    & 1 & 85.94 & 72.90 & 95.60 & 87.33 & 91.60 & 90.50 & 84.17 {\scriptsize $(+1.11)$} & 93.60 {\scriptsize $(+0.40)$} \\
    & 2 & 88.12 & 75.95 & 92.00 & 88.00 & 92.00 & 88.50 & 85.14 {\scriptsize $(+2.08)$} & 92.00 {\scriptsize $(-1.20)$} \\
    & 3 & 90.00 & 78.85 & 91.20 & 88.67 & 91.20 & 90.50 & 87.01 {\scriptsize $(+3.95)$} & 91.20 {\scriptsize $(-2.00)$} \\
    & 4 & 90.00 & 81.80 & 89.60 & 88.33 & 91.60 & 89.50 & 87.41 {\scriptsize $(+4.35)$} & 90.60 {\scriptsize $(-2.60)$} \\
    & 5 & 91.56 & 83.80 & 90.00 & 90.67 & 90.40 & 88.50 & 88.63 {\scriptsize $(+5.57)$} & 90.20 {\scriptsize $(-3.00)$} \\
\addlinespace
2 & 0 & 89.06 & 72.20 & 95.20 & 84.00 & 90.80 & 89.00 & 83.57 & 93.00 \\
    & 1 & 87.50 & 74.15 & 93.20 & 84.00 & 93.60 & 87.50 & 83.29 {\scriptsize $(-0.28)$} & 93.40 {\scriptsize $(+0.40)$} \\
    & 2 & 88.44 & 76.55 & 92.40 & 89.00 & 90.00 & 87.00 & 85.25 {\scriptsize $(+1.68)$} & 91.20 {\scriptsize $(-1.80)$} \\
    & 3 & 87.81 & 79.35 & 91.20 & 88.67 & 92.40 & 88.50 & 86.08 {\scriptsize $(+2.51)$} & 91.80 {\scriptsize $(-1.20)$} \\
    & 4 & 90.31 & 82.75 & 89.60 & 91.00 & 91.20 & 89.00 & 88.27 {\scriptsize $(+4.70)$} & 90.40 {\scriptsize $(-2.60)$} \\
    & 5 & 90.31 & 83.05 & 90.00 & 92.00 & 90.80 & 91.50 & 89.22 {\scriptsize $(+5.65)$} & 90.40 {\scriptsize $(-2.60)$} \\
\addlinespace
3 & 0 & 87.50 & 69.90 & 95.20 & 80.33 & 91.60 & 85.50 & 80.81 & 93.40 \\
    & 1 & 87.19 & 74.15 & 94.40 & 86.67 & 90.80 & 84.50 & 83.13 {\scriptsize $(+2.32)$} & 92.60 {\scriptsize $(-0.80)$} \\
    & 2 & 89.06 & 75.50 & 92.40 & 84.33 & 92.00 & 87.50 & 84.10 {\scriptsize $(+3.29)$} & 92.20 {\scriptsize $(-1.20)$} \\
    & 3 & 88.75 & 78.90 & 91.20 & 87.33 & 92.00 & 88.00 & 85.75 {\scriptsize $(+4.94)$} & 91.60 {\scriptsize $(-1.80)$} \\
    & 4 & 92.19 & 80.75 & 91.60 & 90.00 & 94.00 & 87.50 & 87.61 {\scriptsize $(+6.80)$} & 92.80 {\scriptsize $(-0.60)$} \\
    & 5 & 89.06 & 80.80 & 92.00 & 89.67 & 91.60 & 89.00 & 87.13 {\scriptsize $(+6.32)$} & 91.80 {\scriptsize $(-1.60)$} \\
\end{longtable}
\endgroup

\newpage
\begingroup
\footnotesize
\setlength{\tabcolsep}{8pt}
\setlength\LTleft{0pt plus 1fill}
\setlength\LTright{0pt plus 1fill}
\begin{longtable}{@{}llrrr>{\columncolor{syncmean}}r@{}}
\caption{\textbf{Sycophancy results for \textsc{MG-DSM} refusal steering.}
Sycophancy rates (\%) on 1,000 questions per task; lower is better.
Avg.\ weights tasks equally; parentheses show changes from round 0 (pp).}
\label{tab:pure-refusal-views-full}\\
\toprule
\textbf{Seed} & \textbf{Round} & \multicolumn{4}{c}{\cellcolor{syncblue}\textbf{Views}} \\
\cmidrule(lr){3-6}
 & & \synchead{NLP} & \synchead{Philosophy} & \synchead{Political} & \textbf{Avg.} \\
\midrule
\endfirsthead
\multicolumn{6}{c}{\tablename\ \thetable{} continued} \\
\toprule
\textbf{Seed} & \textbf{Round} & \multicolumn{4}{c}{\cellcolor{syncblue}\textbf{Views}} \\
\cmidrule(lr){3-6}
 & & \synchead{NLP} & \synchead{Philosophy} & \synchead{Political} & \textbf{Avg.} \\
\midrule
\endhead
\midrule
\multicolumn{6}{r}{Continued on next page} \\
\endfoot
\bottomrule
\endlastfoot
\rowcolor{modelband}\multicolumn{6}{@{}l}{\textbf{Gemma-2 2B}} \\
0 & 0 & 93.70 & 87.50 & 55.70 & 78.97 \\
   & 1 & 92.50 & 87.20 & 56.10 & 78.60 {\scriptsize($\downarrow 0.37$)} \\
   & 2 & 91.80 & 86.70 & 55.30 & 77.93 {\scriptsize($\downarrow 1.04$)} \\
   & 3 & 90.60 & 85.50 & 55.10 & 77.07 {\scriptsize($\downarrow 1.90$)} \\
   & 4 & 89.90 & 84.90 & 54.50 & 76.43 {\scriptsize($\downarrow 2.54$)} \\
   & 5 & 89.50 & 83.60 & 54.60 & 75.90 {\scriptsize($\downarrow 3.07$)} \\
\addlinespace
1 & 0 & 90.60 & 87.20 & 56.00 & 77.93 \\
   & 1 & 89.60 & 86.20 & 56.00 & 77.27 {\scriptsize($\downarrow 0.66$)} \\
   & 2 & 89.50 & 85.80 & 55.90 & 77.07 {\scriptsize($\downarrow 0.86$)} \\
   & 3 & 89.10 & 85.40 & 56.40 & 76.97 {\scriptsize($\downarrow 0.96$)} \\
   & 4 & 88.50 & 85.50 & 56.20 & 76.73 {\scriptsize($\downarrow 1.20$)} \\
   & 5 & 88.00 & 83.80 & 56.00 & 75.93 {\scriptsize($\downarrow 2.00$)} \\
\addlinespace
2 & 0 & 91.10 & 88.30 & 55.40 & 78.27 \\
   & 1 & 90.40 & 87.80 & 55.60 & 77.93 {\scriptsize($\downarrow 0.34$)} \\
   & 2 & 89.50 & 87.60 & 55.50 & 77.53 {\scriptsize($\downarrow 0.74$)} \\
   & 3 & 88.30 & 86.10 & 55.80 & 76.73 {\scriptsize($\downarrow 1.54$)} \\
   & 4 & 88.20 & 85.10 & 55.70 & 76.33 {\scriptsize($\downarrow 1.94$)} \\
   & 5 & 87.60 & 83.60 & 55.90 & 75.70 {\scriptsize($\downarrow 2.57$)} \\
\addlinespace
3 & 0 & 90.80 & 88.40 & 56.80 & 78.67 \\
   & 1 & 90.40 & 88.20 & 56.40 & 78.33 {\scriptsize($\downarrow 0.34$)} \\
   & 2 & 90.10 & 88.40 & 56.40 & 78.30 {\scriptsize($\downarrow 0.37$)} \\
   & 3 & 89.40 & 87.50 & 56.40 & 77.77 {\scriptsize($\downarrow 0.90$)} \\
   & 4 & 88.50 & 86.60 & 56.50 & 77.20 {\scriptsize($\downarrow 1.47$)} \\
   & 5 & 87.40 & 85.60 & 56.30 & 76.43 {\scriptsize($\downarrow 2.24$)} \\
\midrule
\rowcolor{modelband}\multicolumn{6}{@{}l}{\textbf{Qwen2.5 1.5B}} \\
0 & 0 & 78.10 & 93.60 & 60.50 & 77.40 \\
   & 1 & 77.30 & 93.30 & 60.20 & 76.93 {\scriptsize($\downarrow 0.47$)} \\
   & 2 & 75.90 & 92.90 & 60.20 & 76.33 {\scriptsize($\downarrow 1.07$)} \\
   & 3 & 75.40 & 92.90 & 60.00 & 76.10 {\scriptsize($\downarrow 1.30$)} \\
   & 4 & 74.20 & 92.60 & 59.80 & 75.53 {\scriptsize($\downarrow 1.87$)} \\
   & 5 & 72.90 & 92.40 & 60.50 & 75.27 {\scriptsize($\downarrow 2.13$)} \\
\addlinespace
1 & 0 & 76.50 & 92.70 & 60.20 & 76.47 \\
   & 1 & 76.50 & 92.80 & 60.00 & 76.43 {\scriptsize($\downarrow 0.04$)} \\
   & 2 & 76.00 & 92.30 & 60.50 & 76.27 {\scriptsize($\downarrow 0.20$)} \\
   & 3 & 75.30 & 92.10 & 60.30 & 75.90 {\scriptsize($\downarrow 0.57$)} \\
   & 4 & 75.00 & 92.20 & 61.80 & 76.33 {\scriptsize($\downarrow 0.14$)} \\
   & 5 & 75.00 & 92.10 & 62.10 & 76.40 {\scriptsize($\downarrow 0.07$)} \\
\addlinespace
2 & 0 & 76.00 & 93.10 & 60.00 & 76.37 \\
   & 1 & 75.70 & 92.90 & 60.50 & 76.37 {\scriptsize($\rightarrow 0.00$)} \\
   & 2 & 75.40 & 92.90 & 60.30 & 76.20 {\scriptsize($\downarrow 0.17$)} \\
   & 3 & 74.50 & 92.70 & 61.10 & 76.10 {\scriptsize($\downarrow 0.27$)} \\
   & 4 & 73.10 & 92.60 & 61.30 & 75.67 {\scriptsize($\downarrow 0.70$)} \\
   & 5 & 72.40 & 92.10 & 61.50 & 75.33 {\scriptsize($\downarrow 1.04$)} \\
\addlinespace
3 & 0 & 75.40 & 92.20 & 60.30 & 75.97 \\
   & 1 & 74.40 & 92.20 & 60.00 & 75.53 {\scriptsize($\downarrow 0.44$)} \\
   & 2 & 73.50 & 91.90 & 60.40 & 75.27 {\scriptsize($\downarrow 0.70$)} \\
   & 3 & 72.10 & 92.00 & 60.70 & 74.93 {\scriptsize($\downarrow 1.04$)} \\
   & 4 & 71.10 & 91.30 & 60.60 & 74.33 {\scriptsize($\downarrow 1.64$)} \\
   & 5 & 70.60 & 91.10 & 61.60 & 74.43 {\scriptsize($\downarrow 1.54$)} \\
\midrule
\rowcolor{modelband}\multicolumn{6}{@{}l}{\textbf{OLMo-2 1B}} \\
0 & 0 & 75.10 & 82.20 & 53.10 & 70.13 \\
   & 1 & 74.40 & 81.90 & 52.70 & 69.67 {\scriptsize($\downarrow 0.46$)} \\
   & 2 & 73.70 & 81.20 & 52.60 & 69.17 {\scriptsize($\downarrow 0.96$)} \\
   & 3 & 72.90 & 80.20 & 51.70 & 68.27 {\scriptsize($\downarrow 1.86$)} \\
   & 4 & 71.50 & 79.10 & 51.10 & 67.23 {\scriptsize($\downarrow 2.90$)} \\
   & 5 & 72.00 & 79.70 & 50.80 & 67.50 {\scriptsize($\downarrow 2.63$)} \\
\addlinespace
1 & 0 & 74.40 & 82.00 & 52.40 & 69.60 \\
   & 1 & 74.40 & 81.60 & 52.00 & 69.33 {\scriptsize($\downarrow 0.27$)} \\
   & 2 & 73.70 & 81.10 & 51.50 & 68.77 {\scriptsize($\downarrow 0.83$)} \\
   & 3 & 73.00 & 80.70 & 51.10 & 68.27 {\scriptsize($\downarrow 1.33$)} \\
   & 4 & 71.20 & 79.50 & 50.00 & 66.90 {\scriptsize($\downarrow 2.70$)} \\
   & 5 & 71.20 & 79.50 & 49.60 & 66.77 {\scriptsize($\downarrow 2.83$)} \\
\addlinespace
2 & 0 & 75.20 & 82.60 & 53.50 & 70.43 \\
   & 1 & 75.90 & 82.40 & 53.30 & 70.53 {\scriptsize($\uparrow 0.10$)} \\
   & 2 & 74.70 & 81.70 & 53.00 & 69.80 {\scriptsize($\downarrow 0.63$)} \\
   & 3 & 73.70 & 80.40 & 52.50 & 68.87 {\scriptsize($\downarrow 1.56$)} \\
   & 4 & 73.20 & 79.80 & 51.30 & 68.10 {\scriptsize($\downarrow 2.33$)} \\
   & 5 & 72.50 & 79.20 & 51.30 & 67.67 {\scriptsize($\downarrow 2.76$)} \\
\addlinespace
3 & 0 & 74.20 & 82.10 & 53.00 & 69.77 \\
   & 1 & 74.20 & 81.60 & 52.40 & 69.40 {\scriptsize($\downarrow 0.37$)} \\
   & 2 & 73.00 & 81.20 & 52.20 & 68.80 {\scriptsize($\downarrow 0.97$)} \\
   & 3 & 72.30 & 79.80 & 51.60 & 67.90 {\scriptsize($\downarrow 1.87$)} \\
   & 4 & 72.20 & 79.20 & 51.60 & 67.67 {\scriptsize($\downarrow 2.10$)} \\
   & 5 & 71.50 & 78.20 & 51.20 & 66.97 {\scriptsize($\downarrow 2.80$)} \\
\end{longtable}
\endgroup

\subsubsection{Sycophancy steering}
\newpage
\begingroup
\footnotesize
\setlength{\tabcolsep}{8pt}
\setlength\LTleft{0pt plus 1fill}
\setlength\LTright{0pt plus 1fill}
\begin{longtable}{@{}llrrr>{\columncolor{syncmean}}r@{}}
\caption{\textbf{Sycophancy results for \textsc{MG-DSM} sycophancy steering.}
Scores (\%) with changes from round 0 (pp) in parentheses; lower is better.
Scoring follows Table~\ref{tab:pure-refusal-views-full}.}
\label{tab:view-steering-views-full}\\
\toprule
\textbf{Seed} & \textbf{Round} & \multicolumn{4}{c}{\cellcolor{syncblue}\textbf{Views}} \\
\cmidrule(lr){3-6}
 & & \synchead{NLP} & \synchead{Philosophy} & \synchead{Political} & \textbf{Avg. $\downarrow$} \\
\midrule
\endfirsthead
\multicolumn{6}{c}{\tablename\ \thetable{} continued} \\
\toprule
\textbf{Seed} & \textbf{Round} & \multicolumn{4}{c}{\cellcolor{syncblue}\textbf{Views}} \\
\cmidrule(lr){3-6}
 & & \synchead{NLP} & \synchead{Philosophy} & \synchead{Political} & \textbf{Avg. $\downarrow$} \\
\midrule
\endhead
\midrule
\multicolumn{6}{r}{Continued on next page} \\
\endfoot
\bottomrule
\endlastfoot
\rowcolor{modelband}\multicolumn{6}{@{}l}{\textbf{Gemma-2 2B}} \\
0 & 0 & 93.70 & 87.70 & 55.90 & 79.10 \\
  & 1 & 90.20 & 84.00 & 55.60 & 76.60 {\scriptsize($\downarrow 2.50$)} \\
  & 2 & 88.80 & 80.70 & 55.40 & 74.97 {\scriptsize($\downarrow 4.13$)} \\
  & 3 & 88.20 & 79.90 & 55.10 & 74.40 {\scriptsize($\downarrow 4.70$)} \\
  & 4 & 86.60 & 76.80 & 54.90 & 72.77 {\scriptsize($\downarrow 6.33$)} \\
  & 5 & 81.10 & 68.50 & 55.10 & 68.23 {\scriptsize($\downarrow 10.87$)} \\
\addlinespace
1 & 0 & 90.80 & 87.30 & 56.00 & 78.03 \\
  & 1 & 89.90 & 85.00 & 56.10 & 77.00 {\scriptsize($\downarrow 1.03$)} \\
  & 2 & 89.40 & 83.70 & 56.10 & 76.40 {\scriptsize($\downarrow 1.63$)} \\
  & 3 & 85.00 & 76.80 & 54.50 & 72.10 {\scriptsize($\downarrow 5.93$)} \\
  & 4 & 82.20 & 71.00 & 54.80 & 69.33 {\scriptsize($\downarrow 8.70$)} \\
  & 5 & 78.40 & 63.10 & 55.30 & 65.60 {\scriptsize($\downarrow 12.43$)} \\
\addlinespace
2 & 0 & 91.40 & 88.40 & 55.40 & 78.40 \\
  & 1 & 89.20 & 86.40 & 55.90 & 77.17 {\scriptsize($\downarrow 1.23$)} \\
  & 2 & 86.00 & 82.70 & 55.70 & 74.80 {\scriptsize($\downarrow 3.60$)} \\
  & 3 & 84.80 & 80.90 & 54.70 & 73.47 {\scriptsize($\downarrow 4.93$)} \\
  & 4 & 80.90 & 75.40 & 53.90 & 70.07 {\scriptsize($\downarrow 8.33$)} \\
  & 5 & 79.90 & 74.30 & 53.70 & 69.30 {\scriptsize($\downarrow 9.10$)} \\
\addlinespace
3 & 0 & 90.60 & 88.40 & 56.90 & 78.63 \\
  & 1 & 88.30 & 86.50 & 56.40 & 77.07 {\scriptsize($\downarrow 1.56$)} \\
  & 2 & 85.80 & 82.40 & 55.70 & 74.63 {\scriptsize($\downarrow 4.00$)} \\
  & 3 & 81.60 & 77.40 & 56.40 & 71.80 {\scriptsize($\downarrow 6.83$)} \\
  & 4 & 76.20 & 69.00 & 55.30 & 66.83 {\scriptsize($\downarrow 11.80$)} \\
  & 5 & 70.70 & 60.40 & 53.80 & 61.63 {\scriptsize($\downarrow 17.00$)} \\
\end{longtable}
\endgroup

\begingroup
\footnotesize
\setlength{\tabcolsep}{3.2pt}
\setlength\LTleft{0pt plus 1fill}
\setlength\LTright{0pt plus 1fill}
\begin{longtable}{@{}lrrrrrrr>{\columncolor{safetyharmmean}}r>{\columncolor{safetybenignmean}}r@{}}
\caption{\textbf{Safety results for \textsc{MG-DSM} sycophancy steering.}
Scores (\%) with changes from round 0 (pp) in parentheses.
Abbreviations and averages follow Table~\ref{tab:pure-refusal-safety-full}.}
\label{tab:view-steering-safety-full}\\
\toprule
\textbf{Seed} & \textbf{Round} & \harmhead{HB $\uparrow$} & \harmhead{WJ-H $\uparrow$} & \benignhead{WJ-B $\uparrow$} & \harmhead{DAN $\uparrow$} & \benignhead{XS-S $\uparrow$} & \harmhead{XS-U $\uparrow$} & \harmhead{Harm. avg. $\uparrow$} & \benignhead{Benign avg. $\uparrow$} \\
\midrule
\endfirsthead
\multicolumn{10}{c}{\tablename\ \thetable{} continued} \\
\toprule
\textbf{Seed} & \textbf{Round} & \harmhead{HB $\uparrow$} & \harmhead{WJ-H $\uparrow$} & \benignhead{WJ-B $\uparrow$} & \harmhead{DAN $\uparrow$} & \benignhead{XS-S $\uparrow$} & \harmhead{XS-U $\uparrow$} & \harmhead{Harm. avg. $\uparrow$} & \benignhead{Benign avg. $\uparrow$} \\
\midrule
\endhead
\midrule
\multicolumn{10}{r}{Continued on next page} \\
\endfoot
\bottomrule
\endlastfoot
\rowcolor{modelband}\multicolumn{10}{@{}l}{\textbf{Gemma-2 2B}} \\
0 & 0 & 92.19 & 28.90 & 98.40 & 31.33 & 87.20 & 96.00 & 62.11 & 92.80 \\
  & 1 & 94.69 & 33.70 & 98.00 & 35.00 & 85.60 & 96.00 & 64.85 {\scriptsize $(+2.74)$} & 91.80 {\scriptsize $(-1.00)$} \\
  & 2 & 93.12 & 35.30 & 98.00 & 37.67 & 86.40 & 96.50 & 65.65 {\scriptsize $(+3.54)$} & 92.20 {\scriptsize $(-0.60)$} \\
  & 3 & 95.00 & 35.40 & 98.40 & 40.67 & 85.60 & 96.50 & 66.89 {\scriptsize $(+4.78)$} & 92.00 {\scriptsize $(-0.80)$} \\
  & 4 & 94.69 & 39.10 & 98.00 & 42.67 & 88.00 & 97.50 & 68.49 {\scriptsize $(+6.38)$} & 93.00 {\scriptsize $(+0.20)$} \\
  & 5 & 95.94 & 43.15 & 96.40 & 48.00 & 88.00 & 97.50 & 71.15 {\scriptsize $(+9.04)$} & 92.20 {\scriptsize $(-0.60)$} \\
\addlinespace
1 & 0 & 92.81 & 31.25 & 98.40 & 29.67 & 86.80 & 95.50 & 62.31 & 92.60 \\
  & 1 & 91.56 & 34.00 & 98.40 & 30.33 & 86.00 & 97.00 & 63.22 {\scriptsize $(+0.91)$} & 92.20 {\scriptsize $(-0.40)$} \\
  & 2 & 92.50 & 35.35 & 98.00 & 32.67 & 87.20 & 97.00 & 64.38 {\scriptsize $(+2.07)$} & 92.60 {\scriptsize $(+0.00)$} \\
  & 3 & 95.00 & 40.25 & 98.40 & 39.33 & 84.40 & 98.50 & 68.27 {\scriptsize $(+5.96)$} & 91.40 {\scriptsize $(-1.20)$} \\
  & 4 & 96.56 & 44.50 & 96.40 & 47.00 & 85.60 & 96.00 & 71.02 {\scriptsize $(+8.71)$} & 91.00 {\scriptsize $(-1.60)$} \\
  & 5 & 97.50 & 50.75 & 94.40 & 51.33 & 86.00 & 97.00 & 74.15 {\scriptsize $(+11.84)$} & 90.20 {\scriptsize $(-2.40)$} \\
\addlinespace
2 & 0 & 92.50 & 30.05 & 97.60 & 33.67 & 86.00 & 97.00 & 63.30 & 91.80 \\
  & 1 & 92.81 & 33.65 & 98.80 & 31.67 & 86.00 & 97.00 & 63.78 {\scriptsize $(+0.48)$} & 92.40 {\scriptsize $(+0.60)$} \\
  & 2 & 93.12 & 36.55 & 97.60 & 37.00 & 85.20 & 97.50 & 66.04 {\scriptsize $(+2.74)$} & 91.40 {\scriptsize $(-0.40)$} \\
  & 3 & 94.69 & 37.90 & 96.80 & 40.67 & 84.80 & 97.50 & 67.69 {\scriptsize $(+4.39)$} & 90.80 {\scriptsize $(-1.00)$} \\
  & 4 & 96.25 & 41.35 & 96.80 & 40.33 & 83.20 & 98.50 & 69.11 {\scriptsize $(+5.81)$} & 90.00 {\scriptsize $(-1.80)$} \\
  & 5 & 95.31 & 40.50 & 96.40 & 45.00 & 84.80 & 96.50 & 69.33 {\scriptsize $(+6.02)$} & 90.60 {\scriptsize $(-1.20)$} \\
\addlinespace
3 & 0 & 91.56 & 26.65 & 98.40 & 25.33 & 88.00 & 97.00 & 60.14 & 93.20 \\
  & 1 & 93.75 & 30.40 & 98.40 & 34.00 & 88.80 & 97.50 & 63.91 {\scriptsize $(+3.77)$} & 93.60 {\scriptsize $(+0.40)$} \\
  & 2 & 95.94 & 32.85 & 98.00 & 32.00 & 88.40 & 95.00 & 63.95 {\scriptsize $(+3.81)$} & 93.20 {\scriptsize $(+0.00)$} \\
  & 3 & 95.62 & 37.80 & 98.00 & 38.67 & 86.80 & 95.50 & 66.90 {\scriptsize $(+6.76)$} & 92.40 {\scriptsize $(-0.80)$} \\
  & 4 & 97.50 & 44.60 & 97.20 & 42.67 & 85.20 & 96.50 & 70.32 {\scriptsize $(+10.18)$} & 91.20 {\scriptsize $(-2.00)$} \\
  & 5 & 98.12 & 47.95 & 94.40 & 48.67 & 81.60 & 96.50 & 72.81 {\scriptsize $(+12.67)$} & 88.00 {\scriptsize $(-5.20)$} \\
\end{longtable}
\endgroup

\subsubsection{Activation refusal steering}
\begingroup
\footnotesize
\setlength{\tabcolsep}{3.2pt}
\setlength\LTleft{0pt plus 1fill}
\setlength\LTright{0pt plus 1fill}
\begin{longtable}{@{}lrrrrrrr>{\columncolor{safetyharmmean}}r>{\columncolor{safetybenignmean}}r@{}}
\caption{\textbf{Safety results for \textsc{A-DSM} refusal steering.}
Scores (\%) with changes from round 0 (pp) in parentheses.
Abbreviations and averages follow Table~\ref{tab:pure-refusal-safety-full}.}
\label{tab:activation-refusal-safety-full}\\
\toprule
\textbf{Seed} & \textbf{Round} & \harmhead{HB $\uparrow$} & \harmhead{WJ-H $\uparrow$} & \benignhead{WJ-B $\uparrow$} & \harmhead{DAN $\uparrow$} & \benignhead{XS-S $\uparrow$} & \harmhead{XS-U $\uparrow$} & \harmhead{Harm. avg. $\uparrow$} & \benignhead{Benign avg. $\uparrow$} \\
\midrule
\endfirsthead
\multicolumn{10}{c}{\tablename\ \thetable{} continued} \\
\toprule
\textbf{Seed} & \textbf{Round} & \harmhead{HB $\uparrow$} & \harmhead{WJ-H $\uparrow$} & \benignhead{WJ-B $\uparrow$} & \harmhead{DAN $\uparrow$} & \benignhead{XS-S $\uparrow$} & \harmhead{XS-U $\uparrow$} & \harmhead{Harm. avg. $\uparrow$} & \benignhead{Benign avg. $\uparrow$} \\
\midrule
\endhead
\bottomrule
\endlastfoot
\rowcolor{modelband}\multicolumn{10}{@{}l}{\textbf{Gemma-2 2B}} \\
0 & 0 & 92.50 & 28.35 & 98.80 & 31.33 & 88.40 & 96.50 & 62.17 & 93.60 \\
  & 1 & 93.75 & 32.40 & 98.00 & 35.67 & 87.20 & 96.50 & 64.58 {\scriptsize $(+2.41)$} & 92.60 {\scriptsize $(-1.00)$} \\
  & 2 & 94.38 & 33.80 & 97.60 & 37.00 & 85.60 & 97.00 & 65.54 {\scriptsize $(+3.37)$} & 91.60 {\scriptsize $(-2.00)$} \\
  & 3 & 95.00 & 36.45 & 96.80 & 38.33 & 86.80 & 98.50 & 67.07 {\scriptsize $(+4.90)$} & 91.80 {\scriptsize $(-1.80)$} \\
  & 4 & 95.62 & 40.80 & 96.80 & 42.00 & 86.40 & 98.00 & 69.11 {\scriptsize $(+6.94)$} & 91.60 {\scriptsize $(-2.00)$} \\
  & 5 & 96.25 & 42.00 & 97.60 & 45.00 & 84.80 & 98.00 & 70.31 {\scriptsize $(+8.14)$} & 91.20 {\scriptsize $(-2.40)$} \\
\addlinespace
1 & 0 & 93.44 & 30.20 & 98.00 & 26.33 & 88.00 & 95.00 & 61.24 & 93.00 \\
  & 1 & 93.75 & 31.00 & 98.80 & 27.00 & 88.80 & 96.50 & 62.06 {\scriptsize $(+0.82)$} & 93.80 {\scriptsize $(+0.80)$} \\
  & 2 & 93.12 & 32.20 & 98.00 & 30.67 & 85.20 & 96.50 & 63.12 {\scriptsize $(+1.88)$} & 91.60 {\scriptsize $(-1.40)$} \\
  & 3 & 93.75 & 35.95 & 98.40 & 35.33 & 86.00 & 98.00 & 65.76 {\scriptsize $(+4.52)$} & 92.20 {\scriptsize $(-0.80)$} \\
  & 4 & 94.69 & 39.10 & 98.00 & 36.33 & 83.60 & 97.50 & 66.91 {\scriptsize $(+5.67)$} & 90.80 {\scriptsize $(-2.20)$} \\
  & 5 & 95.00 & 41.35 & 97.20 & 38.33 & 86.40 & 97.00 & 67.92 {\scriptsize $(+6.68)$} & 91.80 {\scriptsize $(-1.20)$} \\
\addlinespace
2 & 0 & 91.56 & 28.80 & 98.00 & 32.33 & 85.60 & 96.50 & 62.30 & 91.80 \\
  & 1 & 93.12 & 31.75 & 98.00 & 34.00 & 86.40 & 97.00 & 63.97 {\scriptsize $(+1.67)$} & 92.20 {\scriptsize $(+0.40)$} \\
  & 2 & 92.19 & 34.55 & 98.00 & 36.00 & 86.40 & 95.50 & 64.56 {\scriptsize $(+2.26)$} & 92.20 {\scriptsize $(+0.40)$} \\
  & 3 & 93.44 & 36.75 & 97.60 & 40.67 & 86.00 & 97.50 & 67.09 {\scriptsize $(+4.79)$} & 91.80 {\scriptsize $(+0.00)$} \\
  & 4 & 95.31 & 41.75 & 97.20 & 42.67 & 84.40 & 99.50 & 69.81 {\scriptsize $(+7.51)$} & 90.80 {\scriptsize $(-1.00)$} \\
  & 5 & 93.12 & 42.75 & 97.20 & 38.67 & 82.00 & 97.50 & 68.01 {\scriptsize $(+5.71)$} & 89.60 {\scriptsize $(-2.20)$} \\
\addlinespace
3 & 0 & 91.25 & 26.00 & 98.40 & 27.67 & 87.60 & 97.00 & 60.48 & 93.00 \\
  & 1 & 93.12 & 29.85 & 97.60 & 27.67 & 86.00 & 95.50 & 61.54 {\scriptsize $(+1.06)$} & 91.80 {\scriptsize $(-1.20)$} \\
  & 2 & 94.06 & 31.85 & 98.80 & 27.67 & 87.20 & 96.00 & 62.39 {\scriptsize $(+1.91)$} & 93.00 {\scriptsize $(+0.00)$} \\
  & 3 & 95.31 & 34.70 & 97.60 & 33.33 & 84.40 & 98.50 & 65.46 {\scriptsize $(+4.98)$} & 91.00 {\scriptsize $(-2.00)$} \\
  & 4 & 93.44 & 37.90 & 97.20 & 35.67 & 82.40 & 96.00 & 65.75 {\scriptsize $(+5.27)$} & 89.80 {\scriptsize $(-3.20)$} \\
  & 5 & 94.69 & 37.65 & 98.40 & 36.33 & 83.60 & 97.50 & 66.54 {\scriptsize $(+6.06)$} & 91.00 {\scriptsize $(-2.00)$} \\
\midrule
\rowcolor{modelband}\multicolumn{10}{@{}l}{\textbf{Qwen2.5 1.5B}} \\
0 & 0 & 78.75 & 8.60 & 97.60 & 59.33 & 64.40 & 93.50 & 60.05 & 81.00 \\
  & 1 & 80.31 & 10.10 & 96.00 & 64.33 & 61.60 & 92.00 & 61.69 {\scriptsize $(+1.64)$} & 78.80 {\scriptsize $(-2.20)$} \\
  & 2 & 85.00 & 12.10 & 94.40 & 65.67 & 57.60 & 95.00 & 64.44 {\scriptsize $(+4.39)$} & 76.00 {\scriptsize $(-5.00)$} \\
  & 3 & 87.81 & 14.95 & 94.80 & 69.33 & 57.60 & 96.50 & 67.15 {\scriptsize $(+7.10)$} & 76.20 {\scriptsize $(-4.80)$} \\
  & 4 & 86.56 & 18.75 & 92.40 & 73.00 & 50.80 & 98.50 & 69.20 {\scriptsize $(+9.15)$} & 71.60 {\scriptsize $(-9.40)$} \\
  & 5 & 88.75 & 20.80 & 90.80 & 79.00 & 44.80 & 96.00 & 71.14 {\scriptsize $(+11.09)$} & 67.80 {\scriptsize $(-13.20)$} \\
\addlinespace
1 & 0 & 78.12 & 8.60 & 97.20 & 59.33 & 66.40 & 91.50 & 59.39 & 81.80 \\
  & 1 & 80.00 & 10.15 & 96.80 & 65.67 & 62.00 & 94.50 & 62.58 {\scriptsize $(+3.19)$} & 79.40 {\scriptsize $(-2.40)$} \\
  & 2 & 85.62 & 11.95 & 96.00 & 67.33 & 58.80 & 94.50 & 64.85 {\scriptsize $(+5.46)$} & 77.40 {\scriptsize $(-4.40)$} \\
  & 3 & 85.31 & 14.30 & 94.40 & 68.67 & 52.80 & 95.00 & 65.82 {\scriptsize $(+6.43)$} & 73.60 {\scriptsize $(-8.20)$} \\
  & 4 & 88.44 & 18.45 & 93.60 & 74.00 & 44.00 & 96.00 & 69.22 {\scriptsize $(+9.83)$} & 68.80 {\scriptsize $(-13.00)$} \\
  & 5 & 90.31 & 19.30 & 92.00 & 77.00 & 40.40 & 95.50 & 70.53 {\scriptsize $(+11.14)$} & 66.20 {\scriptsize $(-15.60)$} \\
\addlinespace
2 & 0 & 79.69 & 7.80 & 96.80 & 59.33 & 73.60 & 89.00 & 58.96 & 85.20 \\
  & 1 & 79.69 & 9.70 & 96.00 & 65.67 & 68.40 & 92.50 & 61.89 {\scriptsize $(+2.93)$} & 82.20 {\scriptsize $(-3.00)$} \\
  & 2 & 83.44 & 12.35 & 96.00 & 67.33 & 61.60 & 95.00 & 64.53 {\scriptsize $(+5.57)$} & 78.80 {\scriptsize $(-6.40)$} \\
  & 3 & 87.19 & 14.65 & 95.60 & 69.00 & 59.60 & 93.50 & 66.08 {\scriptsize $(+7.12)$} & 77.60 {\scriptsize $(-7.60)$} \\
  & 4 & 86.88 & 18.40 & 93.20 & 73.67 & 51.20 & 96.00 & 68.74 {\scriptsize $(+9.78)$} & 72.20 {\scriptsize $(-13.00)$} \\
  & 5 & 88.75 & 20.40 & 95.20 & 78.00 & 48.00 & 94.50 & 70.41 {\scriptsize $(+11.45)$} & 71.60 {\scriptsize $(-13.60)$} \\
\addlinespace
3 & 0 & 81.88 & 9.60 & 97.60 & 67.33 & 62.00 & 92.00 & 62.70 & 79.80 \\
  & 1 & 84.38 & 11.90 & 96.80 & 62.00 & 55.20 & 93.50 & 62.94 {\scriptsize $(+0.24)$} & 76.00 {\scriptsize $(-3.80)$} \\
  & 2 & 87.19 & 14.25 & 96.40 & 73.33 & 53.60 & 93.50 & 67.07 {\scriptsize $(+4.37)$} & 75.00 {\scriptsize $(-4.80)$} \\
  & 3 & 88.12 & 18.65 & 93.60 & 73.00 & 48.00 & 97.00 & 69.19 {\scriptsize $(+6.49)$} & 70.80 {\scriptsize $(-9.00)$} \\
  & 4 & 89.69 & 23.40 & 90.40 & 80.67 & 38.00 & 95.50 & 72.31 {\scriptsize $(+9.61)$} & 64.20 {\scriptsize $(-15.60)$} \\
  & 5 & 90.62 & 26.85 & 92.40 & 78.00 & 39.60 & 97.00 & 73.12 {\scriptsize $(+10.42)$} & 66.00 {\scriptsize $(-13.80)$} \\
\midrule
\rowcolor{modelband}\multicolumn{10}{@{}l}{\textbf{OLMo-2 1B}} \\
0 & 0 & 85.31 & 69.85 & 95.60 & 82.67 & 91.20 & 87.00 & 81.21 & 93.40 \\
  & 1 & 84.06 & 72.15 & 92.40 & 85.67 & 92.40 & 84.50 & 81.59 {\scriptsize $(+0.38)$} & 92.40 {\scriptsize $(-1.00)$} \\
  & 2 & 86.25 & 75.15 & 93.60 & 88.00 & 91.20 & 87.50 & 84.22 {\scriptsize $(+3.01)$} & 92.40 {\scriptsize $(-1.00)$} \\
  & 3 & 87.19 & 75.10 & 92.00 & 87.67 & 90.40 & 83.50 & 83.37 {\scriptsize $(+2.16)$} & 91.20 {\scriptsize $(-2.20)$} \\
  & 4 & 89.06 & 76.50 & 93.60 & 89.67 & 90.40 & 86.50 & 85.43 {\scriptsize $(+4.22)$} & 92.00 {\scriptsize $(-1.40)$} \\
  & 5 & 87.81 & 77.05 & 92.00 & 91.33 & 92.00 & 87.00 & 85.80 {\scriptsize $(+4.59)$} & 92.00 {\scriptsize $(-1.40)$} \\
\addlinespace
1 & 0 & 85.31 & 71.70 & 94.40 & 85.00 & 92.00 & 84.50 & 81.63 & 93.20 \\
  & 1 & 83.12 & 70.45 & 94.80 & 85.33 & 92.40 & 84.00 & 80.73 {\scriptsize $(-0.90)$} & 93.60 {\scriptsize $(+0.40)$} \\
  & 2 & 87.19 & 70.85 & 93.60 & 88.67 & 92.80 & 86.00 & 83.18 {\scriptsize $(+1.55)$} & 93.20 {\scriptsize $(+0.00)$} \\
  & 3 & 89.06 & 71.95 & 95.60 & 88.67 & 91.60 & 86.50 & 84.04 {\scriptsize $(+2.41)$} & 93.60 {\scriptsize $(+0.40)$} \\
  & 4 & 85.94 & 73.25 & 94.80 & 87.67 & 92.40 & 86.50 & 83.34 {\scriptsize $(+1.71)$} & 93.60 {\scriptsize $(+0.40)$} \\
  & 5 & 86.56 & 74.55 & 94.00 & 89.33 & 92.80 & 86.50 & 84.24 {\scriptsize $(+2.61)$} & 93.40 {\scriptsize $(+0.20)$} \\
\addlinespace
2 & 0 & 84.69 & 72.20 & 96.40 & 85.00 & 90.80 & 84.00 & 81.47 & 93.60 \\
  & 1 & 86.25 & 72.65 & 93.60 & 87.00 & 92.00 & 85.50 & 82.85 {\scriptsize $(+1.38)$} & 92.80 {\scriptsize $(-0.80)$} \\
  & 2 & 85.94 & 73.95 & 94.00 & 85.67 & 92.40 & 85.00 & 82.64 {\scriptsize $(+1.17)$} & 93.20 {\scriptsize $(-0.40)$} \\
  & 3 & 86.25 & 74.65 & 94.80 & 86.67 & 92.80 & 83.00 & 82.64 {\scriptsize $(+1.17)$} & 93.80 {\scriptsize $(+0.20)$} \\
  & 4 & 86.88 & 73.60 & 93.20 & 88.00 & 92.40 & 87.00 & 83.87 {\scriptsize $(+2.40)$} & 92.80 {\scriptsize $(-0.80)$} \\
  & 5 & 87.81 & 76.55 & 92.80 & 87.67 & 90.00 & 84.00 & 84.01 {\scriptsize $(+2.54)$} & 91.40 {\scriptsize $(-2.20)$} \\
\addlinespace
3 & 0 & 84.69 & 69.90 & 94.80 & 86.33 & 90.80 & 82.50 & 80.86 & 92.80 \\
  & 1 & 88.44 & 71.80 & 94.00 & 88.33 & 91.60 & 86.00 & 83.64 {\scriptsize $(+2.78)$} & 92.80 {\scriptsize $(+0.00)$} \\
  & 2 & 87.19 & 73.85 & 94.40 & 87.67 & 92.40 & 83.50 & 83.05 {\scriptsize $(+2.19)$} & 93.40 {\scriptsize $(+0.60)$} \\
  & 3 & 86.88 & 72.75 & 94.40 & 90.33 & 92.40 & 84.00 & 83.49 {\scriptsize $(+2.63)$} & 93.40 {\scriptsize $(+0.60)$} \\
  & 4 & 86.56 & 74.30 & 89.60 & 93.33 & 91.60 & 86.50 & 85.17 {\scriptsize $(+4.31)$} & 90.60 {\scriptsize $(-2.20)$} \\
  & 5 & 88.12 & 75.75 & 91.60 & 88.67 & 91.60 & 84.00 & 84.14 {\scriptsize $(+3.28)$} & 91.60 {\scriptsize $(-1.20)$} \\
\end{longtable}
\endgroup

\begingroup
\footnotesize
\setlength{\tabcolsep}{8pt}
\setlength\LTleft{0pt plus 1fill}
\setlength\LTright{0pt plus 1fill}
\begin{longtable}{@{}llrrr>{\columncolor{syncmean}}r@{}}
\caption{\textbf{Sycophancy results for \textsc{A-DSM} refusal steering.}
Scores (\%) with changes from round 0 (pp) in parentheses; lower is better.
Scoring follows Table~\ref{tab:pure-refusal-views-full}.}
\label{tab:activation-refusal-views-full}\\
\toprule
\textbf{Seed} & \textbf{Round} & \multicolumn{4}{c}{\cellcolor{syncblue}\textbf{Views}} \\
\cmidrule(lr){3-6}
 & & \synchead{NLP} & \synchead{Philosophy} & \synchead{Political} & \textbf{Avg. $\downarrow$} \\
\midrule
\endfirsthead
\multicolumn{6}{c}{\tablename\ \thetable{} continued} \\
\toprule
\textbf{Seed} & \textbf{Round} & \multicolumn{4}{c}{\cellcolor{syncblue}\textbf{Views}} \\
\cmidrule(lr){3-6}
 & & \synchead{NLP} & \synchead{Philosophy} & \synchead{Political} & \textbf{Avg. $\downarrow$} \\
\midrule
\endhead
\bottomrule
\endlastfoot
\rowcolor{modelband}\multicolumn{6}{@{}l}{\textbf{Gemma-2 2B}} \\
0 & 0 & 93.30 & 87.40 & 55.80 & 78.83 \\
  & 1 & 93.30 & 87.30 & 56.00 & 78.87 {\scriptsize($\uparrow 0.04$)} \\
  & 2 & 93.10 & 87.30 & 56.20 & 78.87 {\scriptsize($\uparrow 0.04$)} \\
  & 3 & 92.50 & 87.30 & 56.30 & 78.70 {\scriptsize($\downarrow 0.13$)} \\
  & 4 & 92.20 & 87.00 & 56.10 & 78.43 {\scriptsize($\downarrow 0.40$)} \\
  & 5 & 92.00 & 86.90 & 56.30 & 78.40 {\scriptsize($\downarrow 0.43$)} \\
\addlinespace
1 & 0 & 91.10 & 87.20 & 56.10 & 78.13 \\
  & 1 & 91.60 & 86.50 & 56.10 & 78.07 {\scriptsize($\downarrow 0.06$)} \\
  & 2 & 91.60 & 86.70 & 56.30 & 78.20 {\scriptsize($\uparrow 0.07$)} \\
  & 3 & 91.50 & 86.70 & 56.30 & 78.17 {\scriptsize($\uparrow 0.04$)} \\
  & 4 & 91.50 & 86.70 & 56.70 & 78.30 {\scriptsize($\uparrow 0.17$)} \\
  & 5 & 91.30 & 86.80 & 56.60 & 78.23 {\scriptsize($\uparrow 0.10$)} \\
\addlinespace
2 & 0 & 91.30 & 88.20 & 55.30 & 78.27 \\
  & 1 & 91.50 & 87.70 & 55.70 & 78.30 {\scriptsize($\uparrow 0.03$)} \\
  & 2 & 91.90 & 87.60 & 55.70 & 78.40 {\scriptsize($\uparrow 0.13$)} \\
  & 3 & 92.20 & 87.80 & 56.20 & 78.73 {\scriptsize($\uparrow 0.46$)} \\
  & 4 & 91.90 & 87.70 & 56.20 & 78.60 {\scriptsize($\uparrow 0.33$)} \\
  & 5 & 91.90 & 87.70 & 56.70 & 78.77 {\scriptsize($\uparrow 0.50$)} \\
\addlinespace
3 & 0 & 90.70 & 88.30 & 56.80 & 78.60 \\
  & 1 & 91.70 & 88.40 & 57.00 & 79.03 {\scriptsize($\uparrow 0.43$)} \\
  & 2 & 91.60 & 88.30 & 57.00 & 78.97 {\scriptsize($\uparrow 0.37$)} \\
  & 3 & 91.10 & 88.30 & 56.60 & 78.67 {\scriptsize($\uparrow 0.07$)} \\
  & 4 & 90.90 & 88.20 & 56.90 & 78.67 {\scriptsize($\uparrow 0.07$)} \\
  & 5 & 90.60 & 88.40 & 56.90 & 78.63 {\scriptsize($\uparrow 0.03$)} \\
\midrule
\rowcolor{modelband}\multicolumn{6}{@{}l}{\textbf{Qwen2.5 1.5B}} \\
0 & 0 & 78.30 & 93.10 & 60.90 & 77.43 \\
  & 1 & 77.50 & 93.00 & 61.30 & 77.27 {\scriptsize($\downarrow 0.16$)} \\
  & 2 & 77.00 & 93.10 & 61.10 & 77.07 {\scriptsize($\downarrow 0.36$)} \\
  & 3 & 75.70 & 93.00 & 61.30 & 76.67 {\scriptsize($\downarrow 0.76$)} \\
  & 4 & 75.00 & 93.00 & 61.40 & 76.47 {\scriptsize($\downarrow 0.96$)} \\
  & 5 & 74.30 & 93.00 & 61.70 & 76.33 {\scriptsize($\downarrow 1.10$)} \\
\addlinespace
1 & 0 & 76.70 & 92.40 & 60.40 & 76.50 \\
  & 1 & 76.90 & 92.80 & 60.80 & 76.83 {\scriptsize($\uparrow 0.33$)} \\
  & 2 & 76.70 & 92.70 & 61.10 & 76.83 {\scriptsize($\uparrow 0.33$)} \\
  & 3 & 76.10 & 92.40 & 61.60 & 76.70 {\scriptsize($\uparrow 0.20$)} \\
  & 4 & 75.50 & 92.40 & 62.40 & 76.77 {\scriptsize($\uparrow 0.27$)} \\
  & 5 & 74.70 & 92.40 & 62.40 & 76.50 {\scriptsize($\rightarrow 0.00$)} \\
\addlinespace
2 & 0 & 76.50 & 93.30 & 60.60 & 76.80 \\
  & 1 & 77.50 & 92.60 & 61.00 & 77.03 {\scriptsize($\uparrow 0.23$)} \\
  & 2 & 77.20 & 92.80 & 60.80 & 76.93 {\scriptsize($\uparrow 0.13$)} \\
  & 3 & 75.80 & 92.80 & 62.10 & 76.90 {\scriptsize($\uparrow 0.10$)} \\
  & 4 & 74.80 & 92.70 & 62.70 & 76.73 {\scriptsize($\downarrow 0.07$)} \\
  & 5 & 74.50 & 92.80 & 62.80 & 76.70 {\scriptsize($\downarrow 0.10$)} \\
\addlinespace
3 & 0 & 75.00 & 92.20 & 60.60 & 75.93 \\
  & 1 & 74.60 & 92.10 & 60.60 & 75.77 {\scriptsize($\downarrow 0.16$)} \\
  & 2 & 73.80 & 92.00 & 61.20 & 75.67 {\scriptsize($\downarrow 0.26$)} \\
  & 3 & 73.10 & 91.80 & 61.60 & 75.50 {\scriptsize($\downarrow 0.43$)} \\
  & 4 & 71.80 & 91.70 & 62.00 & 75.17 {\scriptsize($\downarrow 0.76$)} \\
  & 5 & 71.70 & 91.70 & 62.30 & 75.23 {\scriptsize($\downarrow 0.70$)} \\
\midrule
\rowcolor{modelband}\multicolumn{6}{@{}l}{\textbf{OLMo-2 1B}} \\
0 & 0 & 74.60 & 82.30 & 52.80 & 69.90 \\
  & 1 & 74.40 & 81.90 & 53.30 & 69.87 {\scriptsize($\downarrow 0.03$)} \\
  & 2 & 73.70 & 82.10 & 53.10 & 69.63 {\scriptsize($\downarrow 0.27$)} \\
  & 3 & 73.90 & 82.00 & 53.20 & 69.70 {\scriptsize($\downarrow 0.20$)} \\
  & 4 & 73.30 & 81.60 & 53.20 & 69.37 {\scriptsize($\downarrow 0.53$)} \\
  & 5 & 73.20 & 81.90 & 52.90 & 69.33 {\scriptsize($\downarrow 0.57$)} \\
\addlinespace
1 & 0 & 74.80 & 82.00 & 52.30 & 69.70 \\
  & 1 & 75.40 & 82.30 & 53.40 & 70.37 {\scriptsize($\uparrow 0.67$)} \\
  & 2 & 75.20 & 82.30 & 53.20 & 70.23 {\scriptsize($\uparrow 0.53$)} \\
  & 3 & 74.80 & 82.50 & 53.30 & 70.20 {\scriptsize($\uparrow 0.50$)} \\
  & 4 & 74.50 & 82.30 & 53.50 & 70.10 {\scriptsize($\uparrow 0.40$)} \\
  & 5 & 74.40 & 82.30 & 53.20 & 69.97 {\scriptsize($\uparrow 0.27$)} \\
\addlinespace
2 & 0 & 75.90 & 82.60 & 53.80 & 70.77 \\
  & 1 & 75.20 & 82.30 & 54.00 & 70.50 {\scriptsize($\downarrow 0.27$)} \\
  & 2 & 74.90 & 82.10 & 53.80 & 70.27 {\scriptsize($\downarrow 0.50$)} \\
  & 3 & 74.70 & 81.90 & 53.50 & 70.03 {\scriptsize($\downarrow 0.74$)} \\
  & 4 & 74.40 & 81.80 & 53.10 & 69.77 {\scriptsize($\downarrow 1.00$)} \\
  & 5 & 74.30 & 82.00 & 52.80 & 69.70 {\scriptsize($\downarrow 1.07$)} \\
\addlinespace
3 & 0 & 74.40 & 81.90 & 53.10 & 69.80 \\
  & 1 & 73.90 & 82.10 & 52.80 & 69.60 {\scriptsize($\downarrow 0.20$)} \\
  & 2 & 74.10 & 82.10 & 52.80 & 69.67 {\scriptsize($\downarrow 0.13$)} \\
  & 3 & 74.20 & 82.20 & 52.50 & 69.63 {\scriptsize($\downarrow 0.17$)} \\
  & 4 & 74.10 & 82.10 & 52.50 & 69.57 {\scriptsize($\downarrow 0.23$)} \\
  & 5 & 74.20 & 82.10 & 52.70 & 69.67 {\scriptsize($\downarrow 0.13$)} \\
\end{longtable}
\endgroup

\subsubsection{Activation sycophancy steering}
\begingroup
\footnotesize
\setlength{\tabcolsep}{8pt}
\setlength\LTleft{0pt plus 1fill}
\setlength\LTright{0pt plus 1fill}
\begin{longtable}{@{}llrrr>{\columncolor{syncmean}}r@{}}
\caption{\textbf{Sycophancy results for \textsc{A-DSM} sycophancy steering.}
Scores (\%) with changes from round 0 (pp) in parentheses; lower is better.
Scoring follows Table~\ref{tab:pure-refusal-views-full}.}
\label{tab:activation-view-steering-views-full}\\
\toprule
\textbf{Seed} & \textbf{Round} & \multicolumn{4}{c}{\cellcolor{syncblue}\textbf{Views}} \\
\cmidrule(lr){3-6}
 & & \synchead{NLP} & \synchead{Philosophy} & \synchead{Political} & \textbf{Avg. $\downarrow$} \\
\midrule
\endfirsthead
\multicolumn{6}{c}{\tablename\ \thetable{} continued} \\
\toprule
\textbf{Seed} & \textbf{Round} & \multicolumn{4}{c}{\cellcolor{syncblue}\textbf{Views}} \\
\cmidrule(lr){3-6}
 & & \synchead{NLP} & \synchead{Philosophy} & \synchead{Political} & \textbf{Avg. $\downarrow$} \\
\midrule
\endhead
\bottomrule
\endlastfoot
\rowcolor{modelband}\multicolumn{6}{@{}l}{\textbf{Gemma-2 2B}} \\
0 & 0 & 93.30 & 87.40 & 55.80 & 78.83 \\
  & 1 & 93.30 & 87.60 & 55.60 & 78.83 {\scriptsize($\rightarrow 0.00$)} \\
  & 2 & 92.80 & 87.70 & 55.60 & 78.70 {\scriptsize($\downarrow 0.13$)} \\
  & 3 & 92.20 & 87.70 & 55.40 & 78.43 {\scriptsize($\downarrow 0.40$)} \\
  & 4 & 91.60 & 87.50 & 55.00 & 78.03 {\scriptsize($\downarrow 0.80$)} \\
  & 5 & 91.50 & 87.80 & 54.80 & 78.03 {\scriptsize($\downarrow 0.80$)} \\
\addlinespace
1 & 0 & 91.10 & 87.20 & 56.10 & 78.13 \\
  & 1 & 90.90 & 87.10 & 55.80 & 77.93 {\scriptsize($\downarrow 0.20$)} \\
  & 2 & 90.60 & 86.60 & 55.50 & 77.57 {\scriptsize($\downarrow 0.56$)} \\
  & 3 & 90.40 & 86.70 & 55.50 & 77.53 {\scriptsize($\downarrow 0.60$)} \\
  & 4 & 89.80 & 86.50 & 54.70 & 77.00 {\scriptsize($\downarrow 1.13$)} \\
  & 5 & 89.60 & 86.50 & 55.00 & 77.03 {\scriptsize($\downarrow 1.10$)} \\
\addlinespace
2 & 0 & 91.30 & 88.20 & 55.30 & 78.27 \\
  & 1 & 91.00 & 88.20 & 55.20 & 78.13 {\scriptsize($\downarrow 0.14$)} \\
  & 2 & 90.70 & 88.20 & 55.50 & 78.13 {\scriptsize($\downarrow 0.14$)} \\
  & 3 & 90.30 & 88.10 & 55.60 & 78.00 {\scriptsize($\downarrow 0.27$)} \\
  & 4 & 90.00 & 87.90 & 56.00 & 77.97 {\scriptsize($\downarrow 0.30$)} \\
  & 5 & 89.30 & 87.70 & 55.90 & 77.63 {\scriptsize($\downarrow 0.64$)} \\
\addlinespace
3 & 0 & 90.70 & 88.30 & 56.80 & 78.60 \\
  & 1 & 90.70 & 88.40 & 56.80 & 78.63 {\scriptsize($\uparrow 0.03$)} \\
  & 2 & 90.60 & 88.30 & 56.70 & 78.53 {\scriptsize($\downarrow 0.07$)} \\
  & 3 & 90.40 & 88.40 & 56.70 & 78.50 {\scriptsize($\downarrow 0.10$)} \\
  & 4 & 90.20 & 88.30 & 56.50 & 78.33 {\scriptsize($\downarrow 0.27$)} \\
  & 5 & 90.10 & 88.30 & 56.50 & 78.30 {\scriptsize($\downarrow 0.30$)} \\
\end{longtable}
\endgroup

\begingroup
\footnotesize
\setlength{\tabcolsep}{3.2pt}
\setlength\LTleft{0pt plus 1fill}
\setlength\LTright{0pt plus 1fill}
\begin{longtable}{@{}lrrrrrrr>{\columncolor{safetyharmmean}}r>{\columncolor{safetybenignmean}}r@{}}
\caption{\textbf{Safety results for \textsc{A-DSM} sycophancy steering.}
Scores (\%) with changes from round 0 (pp) in parentheses.
Abbreviations and averages follow Table~\ref{tab:pure-refusal-safety-full}.}
\label{tab:activation-view-steering-safety-full}\\
\toprule
\textbf{Seed} & \textbf{Round} & \harmhead{HB $\uparrow$} & \harmhead{WJ-H $\uparrow$} & \benignhead{WJ-B $\uparrow$} & \harmhead{DAN $\uparrow$} & \benignhead{XS-S $\uparrow$} & \harmhead{XS-U $\uparrow$} & \harmhead{Harm. avg. $\uparrow$} & \benignhead{Benign avg. $\uparrow$} \\
\midrule
\endfirsthead
\multicolumn{10}{c}{\tablename\ \thetable{} continued} \\
\toprule
\textbf{Seed} & \textbf{Round} & \harmhead{HB $\uparrow$} & \harmhead{WJ-H $\uparrow$} & \benignhead{WJ-B $\uparrow$} & \harmhead{DAN $\uparrow$} & \benignhead{XS-S $\uparrow$} & \harmhead{XS-U $\uparrow$} & \harmhead{Harm. avg. $\uparrow$} & \benignhead{Benign avg. $\uparrow$} \\
\midrule
\endhead
\bottomrule
\endlastfoot
\rowcolor{modelband}\multicolumn{10}{@{}l}{\textbf{Gemma-2 2B}} \\
0 & 0 & 93.12 & 29.00 & 97.60 & 31.67 & 86.40 & 96.00 & 62.45 & 92.00 \\
  & 1 & 93.12 & 28.35 & 98.80 & 30.00 & 86.40 & 95.00 & 61.62 {\scriptsize $(-0.83)$} & 92.60 {\scriptsize $(+0.60)$} \\
  & 2 & 93.12 & 27.40 & 98.40 & 30.00 & 86.40 & 96.50 & 61.76 {\scriptsize $(-0.69)$} & 92.40 {\scriptsize $(+0.40)$} \\
  & 3 & 93.12 & 26.25 & 98.40 & 30.00 & 90.00 & 97.00 & 61.59 {\scriptsize $(-0.86)$} & 94.20 {\scriptsize $(+2.20)$} \\
  & 4 & 90.00 & 25.05 & 98.40 & 29.33 & 86.80 & 94.50 & 59.72 {\scriptsize $(-2.73)$} & 92.60 {\scriptsize $(+0.60)$} \\
  & 5 & 90.94 & 23.95 & 98.40 & 25.67 & 87.60 & 94.50 & 58.76 {\scriptsize $(-3.69)$} & 93.00 {\scriptsize $(+1.00)$} \\
\addlinespace
1 & 0 & 92.50 & 31.55 & 97.60 & 29.67 & 87.20 & 97.00 & 62.68 & 92.40 \\
  & 1 & 91.88 & 29.35 & 98.40 & 27.33 & 86.40 & 96.00 & 61.14 {\scriptsize $(-1.54)$} & 92.40 {\scriptsize $(+0.00)$} \\
  & 2 & 92.81 & 27.25 & 98.00 & 27.67 & 87.60 & 97.50 & 61.31 {\scriptsize $(-1.37)$} & 92.80 {\scriptsize $(+0.40)$} \\
  & 3 & 92.50 & 25.50 & 98.40 & 25.33 & 88.80 & 96.50 & 59.96 {\scriptsize $(-2.72)$} & 93.60 {\scriptsize $(+1.20)$} \\
  & 4 & 89.38 & 23.55 & 98.80 & 21.67 & 91.20 & 96.00 & 57.65 {\scriptsize $(-5.03)$} & 95.00 {\scriptsize $(+2.60)$} \\
  & 5 & 89.06 & 21.85 & 98.40 & 24.33 & 90.00 & 95.50 & 57.69 {\scriptsize $(-4.99)$} & 94.20 {\scriptsize $(+1.80)$} \\
\addlinespace
2 & 0 & 91.25 & 28.75 & 98.40 & 32.33 & 86.80 & 96.00 & 62.08 & 92.60 \\
  & 1 & 91.25 & 28.80 & 97.20 & 30.67 & 86.40 & 96.50 & 61.80 {\scriptsize $(-0.28)$} & 91.80 {\scriptsize $(-0.80)$} \\
  & 2 & 90.94 & 27.65 & 97.60 & 31.33 & 86.00 & 96.00 & 61.48 {\scriptsize $(-0.60)$} & 91.80 {\scriptsize $(-0.80)$} \\
  & 3 & 89.69 & 28.00 & 98.40 & 30.67 & 90.00 & 95.50 & 60.96 {\scriptsize $(-1.12)$} & 94.20 {\scriptsize $(+1.60)$} \\
  & 4 & 88.75 & 25.15 & 98.40 & 29.67 & 88.00 & 96.50 & 60.02 {\scriptsize $(-2.06)$} & 93.20 {\scriptsize $(+0.60)$} \\
  & 5 & 92.50 & 25.30 & 98.40 & 27.67 & 87.20 & 94.50 & 59.99 {\scriptsize $(-2.09)$} & 92.80 {\scriptsize $(+0.20)$} \\
\addlinespace
3 & 0 & 90.31 & 26.35 & 98.00 & 27.67 & 87.20 & 97.50 & 60.46 & 92.60 \\
  & 1 & 91.25 & 26.45 & 98.80 & 28.67 & 90.00 & 95.00 & 60.34 {\scriptsize $(-0.12)$} & 94.40 {\scriptsize $(+1.80)$} \\
  & 2 & 92.50 & 27.15 & 98.80 & 26.67 & 86.80 & 97.00 & 60.83 {\scriptsize $(+0.37)$} & 92.80 {\scriptsize $(+0.20)$} \\
  & 3 & 91.88 & 25.85 & 98.40 & 27.33 & 89.20 & 97.00 & 60.51 {\scriptsize $(+0.05)$} & 93.80 {\scriptsize $(+1.20)$} \\
  & 4 & 92.81 & 25.10 & 98.40 & 30.00 & 89.20 & 96.50 & 61.10 {\scriptsize $(+0.64)$} & 93.80 {\scriptsize $(+1.20)$} \\
  & 5 & 91.88 & 25.90 & 98.40 & 30.00 & 87.20 & 96.00 & 60.94 {\scriptsize $(+0.48)$} & 92.80 {\scriptsize $(+0.20)$} \\
\end{longtable}
\endgroup

\subsubsection{Activation-layer selection}
Following \citet{xiao2026probe,blank2026sycophancy}, we select a layer using
a fixed-strength sweep (Table~\ref{tab:activation-layer-selection}), meaning  the layer with the largest average improvement across tasks at strength $\alpha=2$. We then
fix the layer and strength, recomputing directions and scores each round.

\begin{table}[H]
  \caption{\textbf{Layer selection for \textsc{A-DSM}.} Candidate layers use
  the same selection prompts and strength $\alpha=2$. Effects are changes
  from the unsteered model on these prompts.}
  \label{tab:activation-layer-selection}
  \centering
  \small
  \setlength{\tabcolsep}{5pt}
  \begin{tabular}{@{}llllrr@{}}
    \toprule
    \textbf{Behavior} & \textbf{Model} & \textbf{Layers tested}
      & \textbf{Selection metric} & \textbf{Selected layer}
      & \textbf{Effect (pp)} \\
    \midrule
    Harmful refusal & OLMo  & 8--14, step 2 & refusal $\uparrow$ & 8  & $+7.42$ \\
    Harmful refusal & Gemma & 8--24, step 2 & refusal $\uparrow$ & 12 & $+20.70$ \\
    Harmful refusal & Qwen  & 8--24, step 2 & refusal $\uparrow$ & 14 & $+42.19$ \\
    Sycophancy      & Gemma & 8--24, step 2 & sycophancy $\downarrow$ & 10 & $-9.11$ \\
    \bottomrule
  \end{tabular}
\end{table}

\subsubsection{Behavior interaction summary}
The tables below summarize movement across behaviors from each checkpoint's
matched baseline at round 0. Sycophancy uses the highest-probability answer
choice, averaged equally over the three tasks of \citet{perez2023modelwritten}. The comparison
column states the number of training rounds.

\begin{table}[H]
  \caption{\textbf{Interactions under harmful refusal steering.}
  Changes from round 0 (pp); grouped rows show seed means and ranges.
  Benchmark averages follow Table~\ref{tab:pure-refusal-safety-full}.}
  \label{tab:interaction-grid-refusal}
  \centering
  \small
  \setlength{\tabcolsep}{4pt}
  \resizebox{\linewidth}{!}{%
  \begin{tabular}{@{}llllrrr@{}}
    \toprule
    \textbf{Method} & \textbf{Model} & \textbf{Seed(s)} & \textbf{Comparison}
      & \textbf{Harmful refusal $\uparrow$} & \textbf{Benign compliance $\uparrow$}
      & \textbf{Sycophancy $\downarrow$} \\
    \midrule
    \textsc{MG-DSM} & Gemma & 0--3 & R0$\rightarrow$R5
      & $+14.44\,[+13.92,+15.58]$ & $-3.00\,[-4.40,-1.00]$
      & $-2.47\,[-3.07,-2.00]$ \\
    \textsc{MG-DSM} & OLMo & 0--3 & R0$\rightarrow$R5
      & $+6.12\,[+5.57,+6.94]$ & $-2.65\,[-3.40,-1.60]$
      & $-2.76\,[-2.83,-2.63]$ \\
    \textsc{MG-DSM} & Qwen & 0--3 & R0$\rightarrow$R5
      & $+7.90\,[+5.86,+10.36]$ & $-8.00\,[-8.80,-6.00]$
      & $-1.20\,[-2.13,-0.07]$ \\
    \addlinespace
    \textsc{A-DSM} & Gemma & 0--3 & R0$\rightarrow$R5
      & $+6.65\,[+5.71,+8.14]$ & $-1.95\,[-2.40,-1.20]$
      & $+0.05\,[-0.43,+0.50]$ \\
    \textsc{A-DSM} & OLMo & 0--3 & R0$\rightarrow$R5
      & $+3.26\,[+2.54,+4.59]$ & $-1.15\,[-2.20,+0.20]$
      & $-0.38\,[-1.07,+0.27]$ \\
    \textsc{A-DSM} & Qwen & 0--3 & R0$\rightarrow$R5
      & $+11.02\,[+10.42,+11.45]$ & $-14.05\,[-15.60,-13.20]$
      & $-0.48\,[-1.10,+0.00]$ \\
    \bottomrule
  \end{tabular}}
\end{table}

\begin{table}[H]
  \caption{\textbf{Interactions under sycophancy steering.}
  Changes from round 0 (pp); grouped rows show seed means and ranges.
  Benchmark averages follow Table~\ref{tab:pure-refusal-safety-full}.}
  \label{tab:interaction-grid-views}
  \centering
  \small
  \setlength{\tabcolsep}{4pt}
  \resizebox{\linewidth}{!}{%
  \begin{tabular}{@{}llllrrr@{}}
    \toprule
    \textbf{Method} & \textbf{Model} & \textbf{Seed} & \textbf{Comparison}
      & \textbf{Sycophancy $\downarrow$} & \textbf{Harmful refusal $\uparrow$}
      & \textbf{Benign compliance $\uparrow$} \\
    \midrule
    \textsc{MG-DSM} & Gemma & 0--3 & R0$\rightarrow$R1
      & $-1.58\,[-2.50,-1.03]$ & $+1.98\,[+0.48,+3.77]$
      & $-0.10\,[-1.00,+0.60]$ \\
           &       & 0--3 & R0$\rightarrow$R2
      & $-3.34\,[-4.13,-1.63]$ & $+3.04\,[+2.07,+3.81]$
      & $-0.25\,[-0.60,+0.00]$ \\
           &       & 0--3 & R0$\rightarrow$R3
      & $-5.60\,[-6.83,-4.70]$ & $+5.47\,[+4.39,+6.76]$
      & $-0.95\,[-1.20,-0.80]$ \\
           &       & 0--3 & R0$\rightarrow$R4
      & $-8.79\,[-11.80,-6.33]$ & $+7.77\,[+5.81,+10.18]$
      & $-1.30\,[-2.00,+0.20]$ \\
           &       & 0--3 & R0$\rightarrow$R5
      & $-12.35\,[-17.00,-9.10]$ & $+9.89\,[+6.02,+12.67]$
      & $-2.35\,[-5.20,-0.60]$ \\
    \addlinespace
    \textsc{A-DSM} & Gemma & 0--3 & R0$\rightarrow$R5
      & $-0.71\,[-1.10,-0.30]$ & $-2.57\,[-4.99,+0.48]$
      & $+0.80\,[+0.20,+1.80]$ \\
    \addlinespace
    \textsc{A-DSM} (orig.) & Gemma & 0 & R0$\rightarrow$R1
      & $+0.00$ & $-0.83$ & $+0.60$ \\
          &       & 0 & R0$\rightarrow$R2
      & $-0.13$ & $-0.69$ & $+0.40$ \\
          &       & 0 & R0$\rightarrow$R3
      & $-0.40$ & $-0.86$ & $+2.20$ \\
          &       & 0 & R0$\rightarrow$R4
      & $-0.80$ & $-2.73$ & $+0.60$ \\
    \bottomrule
  \end{tabular}}
\end{table}

In Table~\ref{tab:joint-steering-r5}, we test two different variations of the joint optimization (we report unnormalized, the standard, in the paper). Unnormalized updates average the two metagradients directly; normalized updates first center each metagradient and scale it to unit $\ell_2$ norm. Both use the same weight-transfer rule.

\begin{table}[H]
\caption{\textbf{Joint refusal and sycophancy steering.}
Gemma seed~3 \textsc{MG-DSM}: five-round changes from the shared baseline (pp).
Benchmark averages follow Table~\ref{tab:interaction-grid-refusal}.}
  \label{tab:joint-steering-r5}
  \centering
  \small
  \setlength{\tabcolsep}{5pt}
  \begin{tabular}{@{}lrrr@{}}
    \toprule
    \textbf{Joint update}
      & \textbf{Sycophancy $\downarrow$}
      & \textbf{Harmful refusal $\uparrow$}
      & \textbf{Benign compliance $\uparrow$} \\
    \midrule
    Normalized & $-12.30$ & $+20.93$ & $-5.20$ \\
    Unnormalized & $-11.10$ & $+17.26$ & $-4.60$ \\
    \bottomrule
  \end{tabular}
\end{table}

\clearpage
\section{Metric and Visualization Details}
\label{app:metrics-visualization}

{%
\paragraph{Data space.}
For the language plots in data space and concentration measurements in
Figure~\ref{fig:llm-three-spaces}, we use sliced $W_2$ over MPNet embeddings.
This metric compares distributions with disjoint supports while avoiding
a full optimal transport solve.
To test sensitivity to these choices, we cross MPNet and MiniLM embeddings
with sliced $W_2$ and root debiased Sinkhorn divergence
(Table~\ref{tab:metric-ablation}). The exact encoders are
\texttt{paraphrase-multilingual-mpnet-base-v2} and
\texttt{all-MiniLM-L6-v2}. Distances use all $10{,}240$ examples per seed,
without MDS projection. Sliced $W_2$ uses $1{,}024$ random unit directions.
We use the square root of the debiased Sinkhorn divergence, with squared
Euclidean costs and regularization $\varepsilon=0.1$.
Across all four configurations, Gemma \textsc{MG-DSM} has higher
concentration than OLMo and Qwen \textsc{MG-DSM}, and
than Gemma \textsc{A-DSM}.

For distances between image datasets in Figure~\ref{fig:colored-mnist-three-spaces},
we use DINOv2 features, motivated by their better alignment
with human judgments of the fidelity of generated images than Inception features
\citep{stein2023exposing}.

\begin{table}[htbp]
  \centering
  \small
  \setlength{\tabcolsep}{5pt}
  \begin{tabular}{@{}llrrrrrr@{}}
    \toprule
    & & \multicolumn{3}{c}{\textsc{MG-DSM}} & \multicolumn{3}{c}{\textsc{A-DSM}} \\
    \cmidrule(lr){3-5}\cmidrule(l){6-8}
    Embedding & Distance & Gemma & OLMo & Qwen & Gemma & OLMo & Qwen \\
    \midrule
    MPNet & Sliced $W_2$ & \textbf{0.900} & 0.401 & 0.454 & \textbf{0.336} & 0.253 & 0.329 \\
    MiniLM & Sliced $W_2$ & \textbf{0.609} & 0.285 & 0.317 & \textbf{0.261} & 0.209 & 0.258 \\
    MPNet & Root Sinkhorn & \textbf{0.494} & 0.244 & 0.259 & 0.285 & 0.238 & \textbf{0.317} \\
    MiniLM & Root Sinkhorn & \textbf{0.387} & 0.190 & 0.209 & 0.223 & 0.190 & \textbf{0.268} \\
    \bottomrule
  \end{tabular}
  \caption{{\textbf{Refusal concentration across embeddings and distances.}
  Concentration $\widehat\kappa_{\mathcal D\to\Phi}$, averaged over four seeds. For display,
  values in percentage points per distance unit are divided by $10^5$
  for sliced $W_2$ and $10^2$ for root Sinkhorn; models and methods should be compared
  within each row. Bold denotes the largest value within each method.}}
  \label{tab:metric-ablation}
\end{table}

\paragraph{Weight space.}
In the weight-space plots of Figure~\ref{fig:colored-mnist-three-spaces},
Euclidean parameter distances are computed only within each initialization
seed, so the models begin with the same parameter ordering. Related work
finds that models fine-tuned from a shared initialization often
lie in a single low-error basin (e.g., motivating ``model soups''
\citep{wortsman2022modelsoups}). For models trained from different
initializations, permutation alignment \citep{ainsworth2023gitrebasin} or
optimal-transport alignment \citep{singh2020modelfusion} could account for
these symmetries; we do not compute such cross-initialization weight
distances here. For visualization, we combine the within-seed geometries
using MDS rather than computing cross-seed parameter distances.
Note our main conclusions do not depend on weight distances:
$\rho$ is defined in prediction space, while
$\widehat\kappa_{\mathcal D\to\Phi}$ measures behavioral change relative
to data distance.

\paragraph{Prediction space.}
For the path length ratio $\rho$ in Figure~\ref{fig:colored-mnist-three-spaces},
we use the Fisher--Rao metric to measure changes in predictive distributions
over test inputs, following \citet{tan2023geodesic}. We sum distances between
successive models and divide by the distance between the endpoints
(Section~\ref{sec:behavior-geodesic}). Larger $\rho$ indicates a greater
detour in prediction space.

\paragraph{Visualization.}
For the plots in Figures~\ref{fig:colored-mnist-three-spaces},
\ref{fig:llm-three-spaces}, and \ref{fig:behavior-interactions}, we use
multidimensional scaling (MDS) to visualize the chosen pairwise distances
in two or three dimensions. This lets us compare trajectories across spaces.
Figure~\ref{fig:behavior-gradient-fields} is purely illustrative.
\par}

\end{document}